\documentclass[11pt]{article}

\usepackage[preprint]{acl}

\usepackage{times}
\usepackage{latexsym}
\usepackage{array}
\usepackage{subcaption}

\usepackage{float}        
\usepackage{rotating}    
\usepackage{multirow} 

\newcommand{\methodpad}[1]{\hspace{0.4em}#1}

\newcommand{\dimblock}[1]{\multirow{6}{*}{\textbf{#1}}}

\newcommand{\diaghead}[1]{\rotatebox{60}{\makebox[3.2em][l]{\scriptsize #1}}}

\usepackage[T1]{fontenc}

\usepackage[utf8]{inputenc}

\usepackage{microtype}

\usepackage{inconsolata}

\usepackage{graphicx}

\usepackage{amsmath}
\usepackage{amssymb}
\usepackage{amsthm}
\usepackage{xspace}
\usepackage{booktabs}

\usepackage{adjustbox}
\usepackage{enumitem}

\usepackage{pgfplots}
\usepackage{pgfplotstable}
\usetikzlibrary{positioning, calc, shapes.geometric}
\usepgfplotslibrary{groupplots}
\pgfplotsset{compat=1.18}

\definecolor{clrGeoPres}{HTML}{377eb8}
\definecolor{clrPCA}{HTML}{e41a1c}
\definecolor{clrRandProj}{HTML}{4daf4a}
\definecolor{clrRandSel}{HTML}{ff7f00}
\definecolor{clrTrunc}{HTML}{984ea3}
\definecolor{clrAuto}{HTML}{17becf}

\pgfplotscreateplotcyclelist{methodcycle}{%
  {fill=clrGeoPres,  draw=clrGeoPres!70!black},
  {fill=clrPCA,      draw=clrPCA!70!black},
  {fill=clrRandProj, draw=clrRandProj!70!black},
  {fill=clrRandSel,  draw=clrRandSel!70!black},
  {fill=clrTrunc,    draw=clrTrunc!70!black},
  {fill=clrAuto,     draw=clrAuto!70!black},
}

\newcommand{\method}{\mbox{GeoPres}\xspace}
\newcommand*\rot{\rotatebox{90}}

\definecolor{geopresblue}{RGB}{31,119,180}
\definecolor{randselorange}{RGB}{255,127,14}
\definecolor{randprojgreen}{RGB}{44,160,44}
\definecolor{aecyan}{RGB}{23,190,207}
\definecolor{pcared}{RGB}{214,39,40}
\definecolor{truncpurple}{RGB}{148,103,189}

\newtheorem{lemma}{Lemma}

\title{On Post-Hoc Dimensionality Reduction of Text Embeddings}

\author{
  Konstantinos Kalyfommatos\textsuperscript{1,2} \quad
  Andrianos Michail\textsuperscript{2} \quad
  Marius Huber\textsuperscript{2} \\
  \textbf{Bill Psomas\textsuperscript{3}} \quad
  \textbf{Simon Clematide\textsuperscript{2} \quad
  Juri Opitz\textsuperscript{2}} \\
  \textsuperscript{1}National and Kapodistrian University of Athens \quad
  \textsuperscript{2}University of Zurich \\
  \textsuperscript{3}VRG, FEE, Czech Technical University in Prague \\
  Correspondence: \texttt{jurialexander.opitz@uzh.ch}  
  }

\begin{document}
\maketitle
\begin{abstract}
Text embeddings are a core representation in modern NLP, supporting tasks such as retrieval, clustering, classification, and semantic search. However, embeddings often have hundreds or thousands of dimensions, creating substantial storage and efficiency challenges at scale. In this work, we present \textbf{a systematic study of post-hoc dimensionality reduction methods} across multiple modern embedding backbones, compression ratios, and downstream tasks. As an additional contribution, we introduce \method, a simple and flexible dimensionality reduction method that explicitly preserves spatial geometry in the form of a linear map directly trained to preserve pairwise distances.  
Our experiments yield both coarse and fine-grained empirical profiles of different post-hoc dimensionality reductions, highlighting their tradeoffs, and shedding light on which tasks are overall more favorable to compressed embeddings. Specifically, \textbf{we find that our simple method statistically significantly outperforms the others}, on average, including in comparisons against more costly and complex non-post-hoc methods. Overall, our study allows to derive practical recommendations for selecting efficient post-hoc dimensionality reduction techniques in text embedding models.\footnote{We release our code: \url{https://github.com/konstantinoskalyfommatos/geopres}. We also share a suite of ready-to-use dimensionality-reduced embedding models: \url{https://huggingface.co/collections/kkalyfo/geopres-projections}.}
\end{abstract}

\section{Introduction}

Text embeddings are central to modern NLP, providing a shared vector space in which texts---documents, queries, sentences---can be compared. Use cases include search, clustering, classification, recommendation, and retrieval-augmented generation \citep[i.a.,][]{reimers-gurevych-2019-sentence,gao2021simcse,muennighoff2022sgptgptsentenceembeddings,behnamghader2024llmvec,opitz-etal-2025-interpretable}.

\begin{figure}
    \centering
    \includegraphics[width=0.965\linewidth]{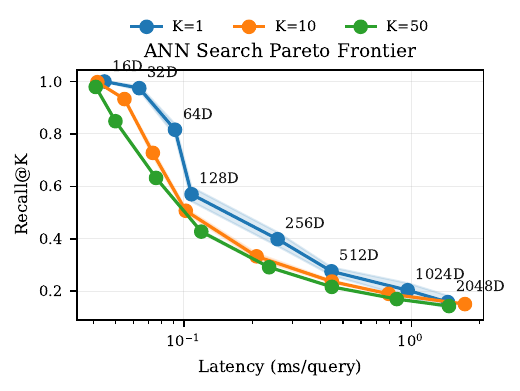}
    \vspace{-6pt}
\caption{Effect of embedding dimensionality on ANN search.
Both query latency and recall@K deteriorate as dimensionality increases, consistent with practical curse-of-dimensionality effects. 
Results are averaged over five runs with 20{,}000 points and 300 queries.}
    \label{fig:ann}
\end{figure}

Due to their utility, embeddings are often produced at massive scale. In unholy combination with their high dimensionality, however, this creates practical pressure points across the stack. Among those are increased storage and memory footprint and increased similarity computation time. Larger dimensionality can even lead to seemingly paradoxical effects in applied search systems. For example, when we run simulations with HNSW  \citep[Hierarchical Navigable Small World Graphs, a typical industry-scale heuristic search procedure;][]{malkov2018efficient}, the retrieval accuracy drops with growing embedding dimensionality (Figure~\ref{fig:ann}). Retraining an embedding model to generate embeddings of lower dimensionality is often not a cost-efficient option.  
All these considerations motivate a very practical question:
\begin{quote}
    \textit{How can the dimensionality of embeddings be efficiently reduced while preserving their representation power?}
\end{quote} 

\noindent In this work, we focus on the family of post-hoc dimensionality reduction methods as they are broadly applicable and computationally lightweight. In particular, we investigate their ability to preserve downstream performance across tasks and embedding models. \emph{Post-hoc} specifically means that a costly modification or retraining of the underlying embedding model is \emph{not} necessary, i.e., a post-hoc method can be immediately applied to any system that produces embeddings, without any constraints or assumptions on what that system may be.

The practical relevance of this issue has also motivated several related studies. For instance, \citet{takeshita-etal-2025-randomly}  found that randomly removing 50\% of dimensions in text embeddings already yields useful results. However, their reported task-accuracy loss of ``less than 10\%'' may still be too large for many applications, and we hypothesize that this loss could be significantly reduced. 

We summarize our contributions as follows:

\begin{enumerate}[topsep=0pt,itemsep=-1ex,partopsep=1ex,parsep=1ex]
    \item We present a systematic empirical study of post-hoc dimensionality reduction methods for modern text embeddings across multiple embedding backbones, compression ratios, and downstream tasks.
    \item We additionally propose \method, a lightweight geometry-preserving linear map trained to preserve pairwise distances. We find that this simple method is robust and broadly applicable, significantly outperforming other methods.
    \item We analyze the relationship between intrinsic geometric preservation metrics and downstream embedding performance, finding that preserving similarity rankings strongly correlates with task utility.
    \item Based on our experimental results, we derive practical recommendations for selecting dimensionality reduction techniques under different deployment scenarios.
\end{enumerate}

\section{Related Work}

From a theoretical perspective, random projections based on the Johnson--Lindenstrauss (JL) lemma guarantee approximate distance preservation under dimensionality reduction \citep{johnson1984extensions}. Empirical studies demonstrate that such simple, model-agnostic methods can perform competitively in practice \citep{bingham2001random,zhang-etal-2024-evaluating-unsupervised}. Complementing this view, recent work shows that even randomly removing a substantial fraction of embedding dimensions leads to only moderate degradation in downstream performance, further suggesting significant redundancy in modern embedding spaces \citep{takeshita-etal-2025-randomly}.

In contrast, established manifold learning techniques such as t-SNE, UMAP, and Isomap construct low-dimensional representations by jointly optimizing over a fixed dataset, preserving local or global geometric structure \citep{van_der_maaten2008,mcinnes2018umap,tenenbaum2000isomap}. However, they do not produce an explicit out-of-sample mapping: each new point requires refitting over the full dataset, which greatly limits their applicability in embedding systems.

The autoencoder~\citep{hinton2006reducing} and Principal Component Analysis (PCA)~\citep{pearson1901lines,hotelling1933analysis} are standard dimensionality reduction techniques. A closely related variant of PCA is proposed by \citet{su2021whiteningsentencerepresentationsbetter}, who whiten the sentence embedding distribution to mitigate anisotropy, additionally rescaling each retained component to unit variance.

Matryoshka Representation Learning \citep[MRL,][]{kusupati2022matryoshka} introduces a nested optimization objective that hierarchically organizes information across embedding dimensions, enabling truncation-based reduction without retraining. While effective, such approaches are tightly coupled to the training process and therefore limited to models explicitly designed for this objective. Thus, while we include MRL in our comparisons as another reference point, it can be clearly differentiated from the  post-hoc approaches.

Overall, prior work highlights a tradeoff between structural fidelity, computational efficiency, and general applicability, motivating our focus on lightweight, post-hoc approaches that can operate on arbitrary embeddings while preserving their geometric and semantic properties.

\section{Method} \label{sec:method}
    \subsection{Defining the Post-Hoc Setting} \label{sec:formal_research_problem}

    Given a function $g: X \rightarrow Y \subseteq \mathbb{R}^n$, where $X$ is an arbitrary set\footnote{In the present context, $g$ is a \emph{frozen} embedding model, and $X$ is a set of sentences/documents.} and $n$ is large, and given $k < n$, we are interested in a function $f^*: Y \rightarrow \mathbb{R}^k$, with the property that downstream task performance achieved by $f^* \circ g$ closely matches that of $g$. With such a function, for any $x \in X$, the embedding $f^*(g(x)) \in \mathbb{R}^k$ serves as a low-dimensional representative of $g(x) \in\mathbb{R}^n$. 

    Note that our definition of the post-hoc setting does not impose any 
    assumptions or constraints on the original vector-generating function 
    $g$---it can be any system that outputs fixed-size vectors.\footnote{Nor do we 
    assume anything about the modality of $X$. Thus, the formulation applies to 
    any fixed-size vector representation, though we evaluate on text 
    embeddings throughout.} This makes our setting straightforward, but also 
    very general and practical.

    \subsection{\method} \label{sec:idea}
    We propose a very simple, but understudied way of performing post-hoc dimensionality reduction.
    
    We generate a large collection of high-dimensional vectors using $g$, which serve as training data to approximate $f^*$ with a linear model $f(y) = W y$, optimized via backpropagation (Section~\ref{sec:training_setup}) using a distance-preserving loss (Equation~\eqref{eq:definition_of_loss}). This approach rests on two hypotheses: (i) a linear function with the desired properties exists; and (ii) preserving intrinsic properties for a large set of vectors in the image of $g$ is predictive of downstream task performance.
    
    \paragraph{Loss.}
    Formally, let $\mathcal{B} = \{y_1, y_2, \dots, y_m\} \subseteq \mathbb{R}^n$ be a large training batch. For $y_i, y_j \in \mathcal{B}$, let $d_{i,j}$ denote the Euclidean distance between $y_i$ and $y_j$, and let $d_{i,j}^{f}$ denote the Euclidean distance between $f(y_i)$ and $f(y_j)$. The loss is defined as
    {\setlength{\abovedisplayskip}{3pt}
    \setlength{\belowdisplayskip}{3pt}
    \setlength{\abovedisplayshortskip}{0pt}
    \setlength{\belowdisplayshortskip}{0pt}
    \begin{equation}\label{eq:definition_of_loss}
        \mathcal{L} = \frac{1}{\binom{m}{2}} \sum_{i < j}
        \left( d_{i,j} - d_{i,j}^{f} \right)^2.
    \end{equation}}

    The intuition is that downstream tasks rely on the relative geometry of the space (which points lie ``close'' to which). \method therefore wants $f$ to preserve this geometry: distances between reduced embeddings should match those between the original ones. Since cosine similarity is the predominant metric in downstream evaluation, one might expect optimizing for cosine similarity preservation to yield better results. Contrary to this expectation, our findings indicate that optimizing for Euclidean distance preservation yields slightly better results. Experiments with alternative loss functions are discussed in Section~\ref{sec:alternative_loss_functions}.

    \paragraph{Theoretical Motivation of \method.} 
    
    First, there is an interesting triangular link connecting \method to the JL lemma and simultaneously to how random matrices are initialized in contemporary frameworks. Recall that the JL lemma asserts that randomly projecting a dataset into a lower-dimensional space preserves pairwise distances with high probability \citep{johnson1984extensions}. At the same time, linear layers in PyTorch are initialized with weights from a mean-centered uniform distribution, and therefore the resulting random matrix satisfies the conditions of the JL lemma~\cite{Vershynin_2018}, as stated in Appendix~\ref{sec:JL_lemma}. Thus, when initializing $f$ in \method, the map starts out as preserving pairwise distances up to a global scale factor, and training it with a distance-preserving objective can be seen as ``refining'' the preservation of pairwise distances for the specific $g$.
    
    
    Second, we note that our loss coincides with that used in metric multidimensional scaling (mMDS;~\citealp{kruskal1964}), which is a method that finds a lower-dimensional representation of some given dataset, but without producing any map. Our method can thus be interpreted as a ``parametric'' version of mMDS, that is, one that produces an explicit linear map $f$ applicable to unseen input vectors.
    This also justifies the need for gradient descent in \method, as the loss we use is known to be non-convex under a linear map~\cite{borg_groenen_scaling}.
    
    Finally, \method can be seen as a variation of PCA.
    Indeed, while PCA is usually formulated as maximizing retention of variance of the data under dimensionality reduction, for centered data it is mathematically equivalent to minimizing \(\Vert G - G^{f}\Vert_{F}\), subject to $f$ linear, where \(G\) and \(G^{f}\) are the Gram matrices (that is, the matrices containing the pairwise dot products of the data points) of the original and the dimension-reduced dataset, respectively, and \(\Vert\cdot\Vert_{F}\) denotes the Frobenius norm of a matrix~\cite{borg_groenen_scaling}.
    In other words, the map produced by PCA is a linear map that retains pairwise dot products as well as possible.
    Minimizing the loss in Equation~\eqref{eq:definition_of_loss} is equivalent to minimizing \(\Vert D - D^{f}\Vert_{F}\), where \(D\) and \(D^{f}\) are the pairwise-distance matrices of the original and the dimension-reduced dataset, respectively.
    From this perspective, \method can thus be thought of as an analogue of PCA that preserves pairwise distances rather than pairwise dot products. 
    

\section{Experimental Setup} \label{sec:experiments}
    \subsection{Backbones and Target Dimensions}\label{sec:backbones}
    We experiment with four widely used embedding models as backbones, chosen for their architectural diversity, practical relevance, and computational efficiency. 
\paragraph{jinaai/jina-embeddings-v2-small-en (Jina) \citep{guntner2023jina}}
A 33M-parameter English-only model based on a modified BERT architecture (JinaBERT). It produces non-\(\ell_2\)-normalized 512-dimensional embeddings via mean pooling. 

\paragraph{sentence-transformers/all-mpnet-base-v2 (MPNet) \citep{reimers-gurevych-2019-sentence}}
A 110M-parameter English-only sentence embedding model, fine-tuned on large-scale sentence-pair data, based on MPNet \citep{song2020mpnet}. It produces  \(\ell_2\)-normalized 768-dimensional embeddings via mean pooling.

\paragraph{Alibaba-NLP/gte-multilingual-base (mGTE) \citep{zhang2024mgte}}
A 305M-parameter multilingual text encoder (mGTE-TRM). It produces \(\ell_2\)-normalized 768-dimensional embeddings via [CLS] pooling.

\paragraph{Qwen/Qwen3-Embedding-0.6B (Qwen) \citep{zhang2025qwen3embedding}}
A 0.6B-parameter decoder-based model built on the Qwen3-0.6B-Base LLM \citep{qwen3llm2025}. Unlike the encoder backbones, it uses last-token pooling, producing  \(\ell_2\)-normalized 1024-dimensional embeddings.

\paragraph{Tested Dimensions and MRL Support.}
We test on the following target dimensions: 512 (for the Qwen model only), 256, 128, 64, 32, and the edge case of 2. Since the models' output dimensions differ, reducing to these target dimensions corresponds to a different percentage of dimensions retained for each model. Appendix~\ref{backbone_ratios} gives further details. Among the four models, mGTE and Qwen support MRL at all of the target dimensions listed above except the edge case of 2; MPNet and Jina do not support MRL.

    \paragraph{Training Setup.}\label{sec:training_setup}

   We sample 10{,}000{,}000 text passages from the English subset of the Colossal Clean Crawled Corpus (C4)~\citep{raffel2020c4}, a massive web-crawled corpus. We hypothesize that random sampling is sufficient for our objective: because $f$ is trained only to preserve the intrinsic geometry of a fixed embedding distribution (rather than to model any downstream task or domain), we primarily need broad coverage of ``typical'' points in the backbone's latent space. Samples from a large, heterogeneous corpus such as C4 provide a broad mixture of topics and styles, making them suitable for this objective. We also hypothesize that English data alone suffices even for multilingual backbones: since $f$ operates purely on the embedding space rather than on raw text tokens, it is the geometry of that space that we aim to model (we empirically examine this assumption in Section~\ref{sec:analysis}). Details on the optimizer, learning rate, validation, etc.\ are found in Appendix~\ref{optimizer_details}.

    \paragraph{Compute Statement.}
    For 10{,}000{,}000  training examples and 10 epochs, \method converges in about 10 minutes on average on a single RTX 3090 GPU, i.e., on commercially available hardware. At inference time, all methods require only lightweight operations on the original embeddings, and thus their added cost is negligible compared to the backbone. Since we evaluate all methods on a broad range of tasks and dimensions, we use a V100 cluster.

\begin{figure*}
    \centering
    \begin{subfigure}[b]{0.48\textwidth}
    \centering
    \includegraphics[height=7.5cm]{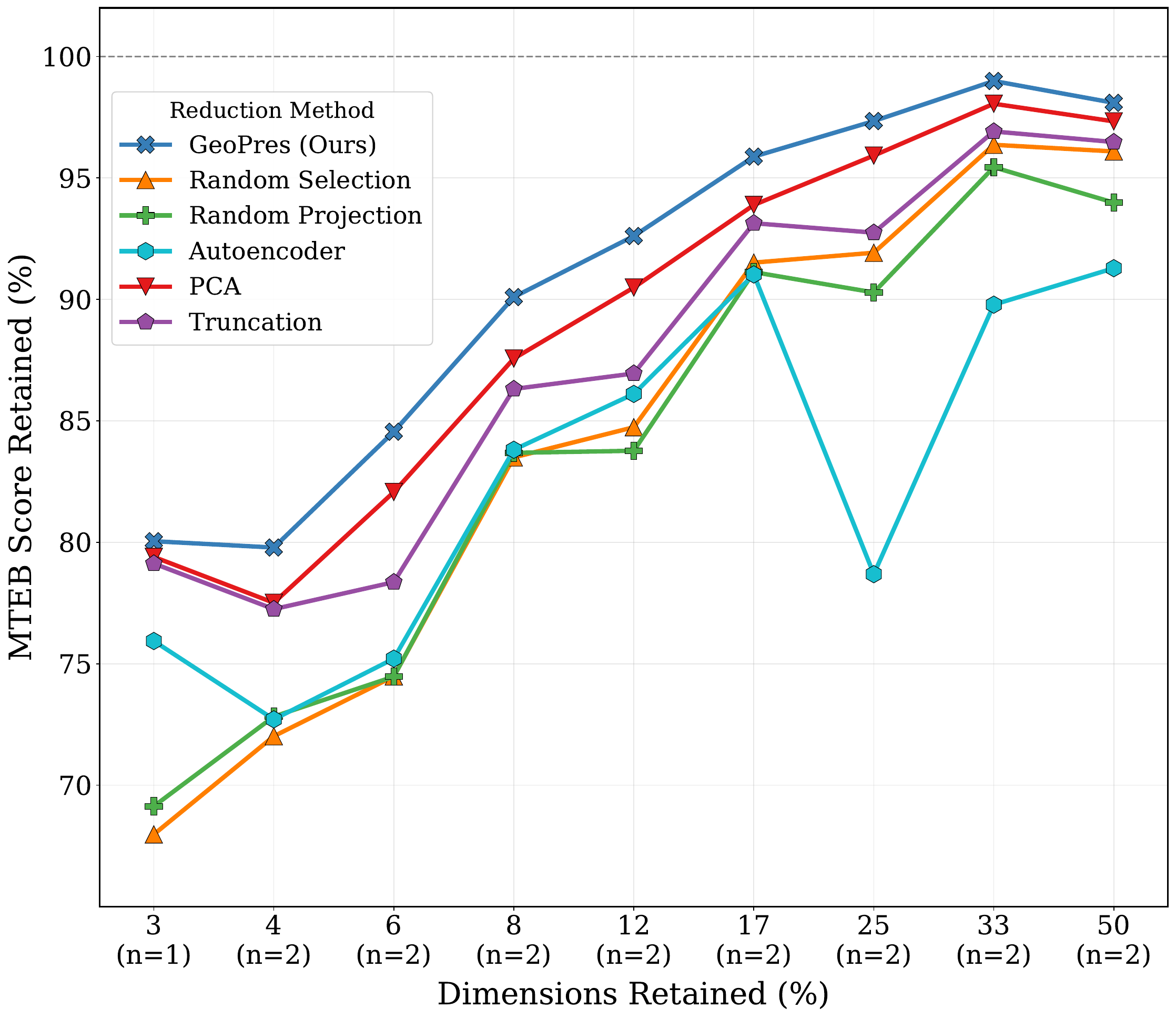}
    \caption{Each point denotes the average value over the $n$ backbones available at that ratio.}
    \label{fig:average_methods_plot}
\end{subfigure}
\hfill
\begin{subfigure}[b]{0.48\textwidth}
    \centering
    \vspace{-6.5pt}
    \includegraphics[height=7.5cm]{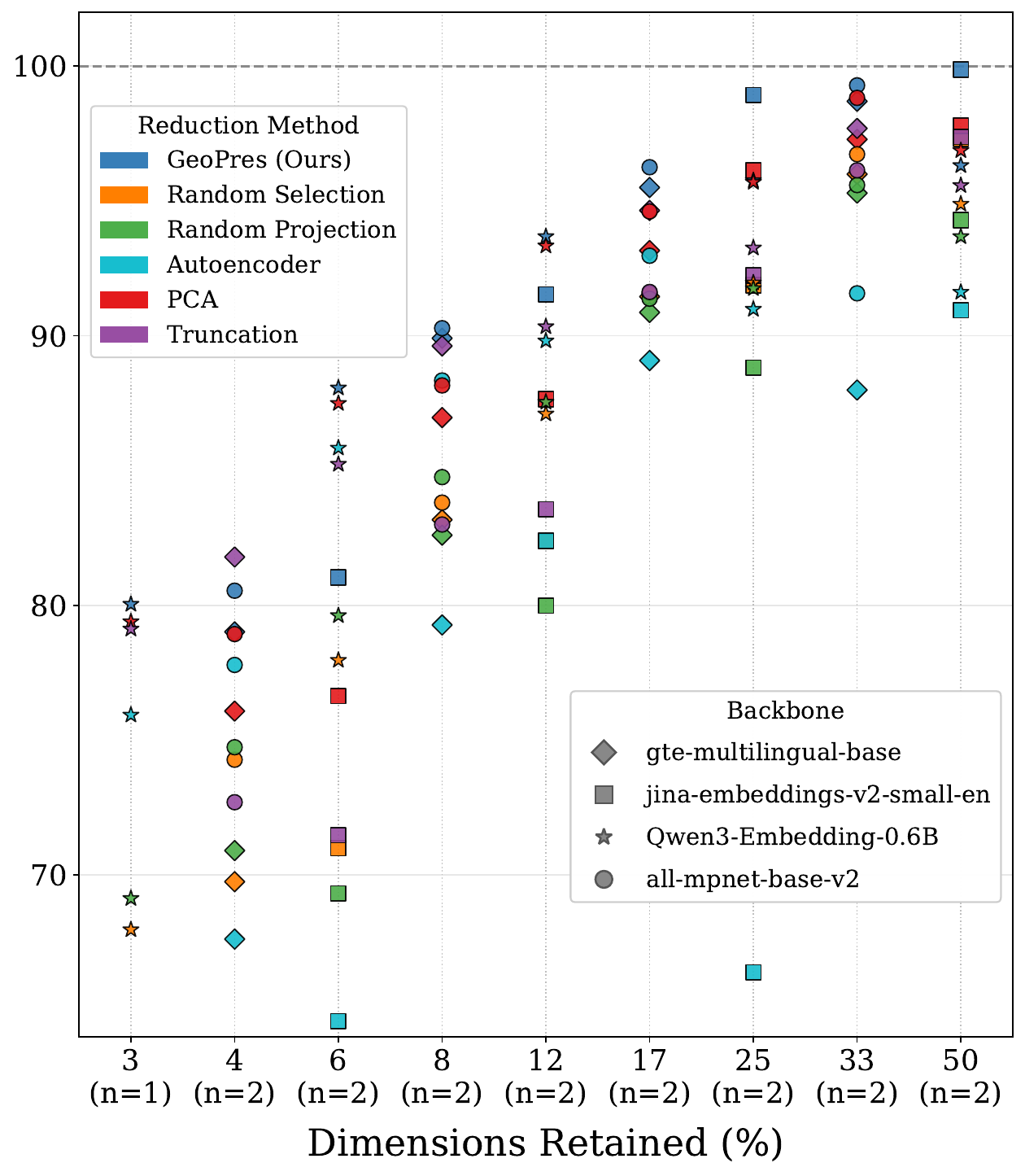}
    \caption{Each point is one backbone–method–dimension configuration.}
    \label{fig:scatter_plot}
\end{subfigure}
\caption{MTEB score retained vs.\ fraction of original embedding dimensions retained. Because backbones differ in native output dimensionality (512--1024) but are reduced to a shared set of target dimensions, each retention ratio is reached by only a subset of backbones; $n$ gives the number of backbones per ratio (see Appendix~\ref{backbone_ratios}).}
\end{figure*}

    \subsection{Baselines} \label{sec:baselines}
    We study the following baselines that are widely used in research and industry \citep{berahmand2024autoencoders,takeshita-etal-2025-randomly}, viewing each through the lens of our defined post-hoc setting. We also report truncation of MRL-trained backbones, which does not fall into this setting, as an additional reference point.

    \paragraph{Autoencoder.}
    The autoencoder~\cite{hinton2006reducing} is an intuitive baseline for neural dimensionality reduction. It consists of an encoder $f_{\text{enc}}: \mathbb{R}^n \rightarrow \mathbb{R}^k$ and a decoder $f_{\text{dec}}: \mathbb{R}^k \rightarrow \mathbb{R}^n$, with $f_{\text{enc}}$ parameterized as a single-layer network with a ReLU activation and $f_{\text{dec}}$ as a linear layer, trained jointly to minimize the mean squared  reconstruction loss $\frac{1}{|\mathcal{B}|} \sum_{y_i \in \mathcal{B}} \left\| y_i - f_{\text{dec}}(f_{\text{enc}}(y_i)) \right\|_2^2$ (where \(\mathcal{B}\) denotes a training batch). At inference time, only the encoder $f_{\text{enc}}$ is used as the projection head, discarding the decoder.\footnote{The autoencoder is trained under the same setup as our proposed model.  
    Unlike our method, the autoencoder is trained to minimize reconstruction error in the input space, with no explicit objective to preserve geometric structure in the target space.}

    \paragraph{Random Selection.}
    Following \citet{takeshita-etal-2025-randomly}, random selection uniformly samples a subset $S \subset \{1, \ldots, n\}$ 
    of size $k$ without replacement, and retains only those dimensions: 
    $y_S \in \mathbb{R}^k$. Unlike truncation, the selected 
    dimensions are not necessarily the leading ones. The random subset $S$ is fixed 
    at evaluation time for reproducibility.

    \paragraph{Random Projection.}
    A random matrix $W_{\text{rand}} \in \mathbb{R}^{k \times n}$ is sampled once and then fixed. Its entries are drawn i.i.d.\ from $\mathcal{N}(0, 1)$, and it is used to project $y$ as $z = W_{\text{rand}}y \in \mathbb{R}^k$. This construction is motivated by the JL lemma~\citep{johnson1984extensions}, which guarantees the existence of a linear map preserving all pairwise distances up to a factor $1\pm\varepsilon$ when $k = \mathcal{O}(\varepsilon^{-2}\log m)$, for a distortion tolerance $\varepsilon > 0$ and $m$ data points. Indeed, this linear map can be taken to be a matrix with i.i.d.\ Gaussian entries~\citep{10.1002/rsa.10073}.\footnote{The original proof of the lemma instead uses a random orthogonal projection.} Random projection is thus an ideal baseline for our approach, because our method directly optimizes the projection weights to preserve distances.
    
    \paragraph{Principal Component Analysis (PCA).}
    PCA~\cite{pearson1901lines,hotelling1933analysis} is a long-standing but still broadly applied reduction method. Let $\mu \in \mathbb{R}^n$ denote the mean of the training embeddings and $Y \in \mathbb{R}^{m \times n}$ the matrix of mean-centered training embeddings. PCA computes an orthonormal basis for $\mathbb{R}^n$ by performing an eigendecomposition of the empirical covariance matrix $\Sigma = \frac{1}{m} Y^\top Y \in \mathbb{R}^{n \times n}$. The eigenvectors corresponding to the $k$ largest eigenvalues form the projection matrix $W_{\text{PCA}} \in \mathbb{R}^{k \times n}$. At inference time, the vector $y \in \mathbb{R}^n$ is projected as $z = W_{\text{PCA}}(y - \mu) \in \mathbb{R}^k$.\footnote{In practice, $W_{\text{PCA}}$ is estimated from a subset of $m = 300{,}000$ embeddings sampled from the precomputed training set. The choice of 300{,}000 vectors is intended to provide a stable estimate of the leading principal components. Since all evaluated embedding dimensions satisfy $n \leq 1024$, this sample size is several hundred times larger than the ambient dimension, and is therefore a conservative choice for estimating the empirical covariance structure used by PCA.}

    \paragraph{Truncation \& Matryoshka (MRL).}
    Truncation retains only the first $k$ dimensions of each embedding vector, yielding the projection $y_{1:k} \in \mathbb{R}^k$. This is a parameter-free and computationally trivial baseline. For backbones supporting MRL, truncation is the intended inference-time mechanism, as MRL explicitly encourages the model to encode coarse-grained information in the leading dimensions and finer-grained information in later ones~\citep{kusupati2022matryoshka}. For non-MRL backbones, however, no such ordering is guaranteed.
    
    MRL does \emph{not} fall into the post-hoc setting as defined above, as it is a method applied during an embedding model's training. Hence, we view MRL-based truncation (when it is available in a model) as an interesting reference point rather than a comparable baseline.

        \subsection{Evaluation Tasks and Metric}\label{sec:extrinsic_evaluation}
        We evaluate on four general task groups from the Massive Text Embedding Benchmark (MTEB)~\citep{muennighoff-etal-2023-mteb}: Semantic Textual Similarity (STS), Retrieval, Classification, and Clustering. For each task, we report the average of the primary metric over the test split of all included datasets. Following the notation of Section~\ref{sec:method}, let $g: X \rightarrow \mathbb{R}^n$ denote the backbone embedding model and $f: \mathbb{R}^n \rightarrow \mathbb{R}^k$ the dimensionality reduction mapping. For a given task metric $M$, to ensure best comparability across the dimensionality reduction methods, we propose the \textbf{normalized score} of the composition $f \circ g$ relative to the backbone alone as:
        {\setlength{\abovedisplayskip}{3pt}
        \setlength{\belowdisplayskip}{3pt}
        \setlength{\abovedisplayshortskip}{0pt}
        \setlength{\belowdisplayshortskip}{0pt}
        \begin{equation}
            \widetilde{M}(f \circ g) = \frac{M(f \circ g)}{M(g)},
        \end{equation}}
        where $M(f \circ g)$ denotes the value of the metric obtained using the reduced-dimensional embeddings $f(g(x))$, and $M(g)$ is the value of the metric using the backbone's high-dimensional embeddings $g(x)$. A normalized score of $\widetilde{M}(f \circ g) =1$ indicates perfect preservation of the original performance, while values below $1$ reflect performance degradation. This normalization allows us to directly compare the relative efficacy of different dimensionality reduction methods across diverse tasks and backbones. The score can exceed 1 when the reduced embedding achieves a higher evaluation score than the original backbone embedding. 

    \begin{figure*}
      \centering
      \pgfplotsset{
barbase/.style={
    ybar=0.5pt,
    bar width      = 1pt,
    width          = 4.8cm,
    height         = 4.5cm,
    ymin = 40, ymax = 107,
    ytick          = {40,50,60,70,80,90,100},
    yticklabels    = {40,50,60,70,80,90,100},
    tick label style = {font=\tiny},
    axis x line    = bottom,
    axis y line    = left,
    enlarge x limits = 0.14,
    cycle list name  = methodcycle,
    ymajorgrids    = true,
    grid style     = {draw=gray!25, line width=0.4pt},
    extra y ticks  = {100},
    extra y tick style = {
      grid=major,
      grid style={dashed, gray!50, line width=0.4pt},
    },
    extra y tick labels = {},
    xtick align    = outside,
    x tick label style = {rotate=40, anchor=east, xshift=2pt, font=\tiny},
  },
toprow/.style={
  xticklabels=\empty,
  xlabel={},
},
noylabels/.style={
  yticklabels=\empty,
  ylabel={},
},
nonmrlx/.style={
  symbolic x coords = {4.2,8.3,12.5,25.0,33.3,50.0},
  xtick = data,
  xticklabels = {4,8,12,25,33,50},
},
mrlx/.style={
  symbolic x coords = {4.2,8.3,12.5,25.0,33.3,50.0},
  xtick = data,
  xticklabels = {4,8,12,25,33,50},
},
GeoPresStyle/.style={
  draw=geopresblue!80!black,
  fill=geopresblue!80!white,
},
RandSelStyle/.style={
  draw=randselorange!80!black,
  fill=randselorange!80!white,
},
RandProjStyle/.style={
  draw=randprojgreen!80!black,
  fill=randprojgreen!80!white,
},
AEStyle/.style={
  draw=aecyan!80!black,
  fill=aecyan!80!white,
},
PCAStyle/.style={
  draw=pcared!80!black,
  fill=pcared!80!white,
},
TruncStyle/.style={
  draw=truncpurple!80!black,
  fill=truncpurple!80!white,
},
}
 
\newcommand{\barsix}[1]{%
  \addplot+[GeoPresStyle]  table[x=pct_retained, y=GeoPres,           col sep=comma]{#1};%
  \addplot+[RandSelStyle]  table[x=pct_retained, y=random_selection,  col sep=comma]{#1};%
  \addplot+[RandProjStyle] table[x=pct_retained, y=random_projection, col sep=comma]{#1};%
  \addplot+[AEStyle]       table[x=pct_retained, y=autoencoder,       col sep=comma]{#1};%
  \addplot+[PCAStyle]      table[x=pct_retained, y=pca,               col sep=comma]{#1};%
  \addplot+[TruncStyle]    table[x=pct_retained, y=truncation,        col sep=comma]{#1};%
}

\begin{tikzpicture}
 
\begin{groupplot}[
  group style = {
    group size     = 4 by 2,
    horizontal sep = 0.3cm,
    vertical sep   = 0.35cm,
  },
  barbase,
]
 
\nextgroupplot[
  nonmrlx,
  toprow,
  title        = {STS},
  title style  = {font=\small, yshift=-6pt},
]
\barsix{figs/multi_plot/plot_bar_NonMRL_STS.csv}
 
\nextgroupplot[
nonmrlx,
toprow,
noylabels,
title={Retrieval}, 
title style={font=\small, yshift=-6pt}]
\barsix{figs/multi_plot/plot_bar_NonMRL_Retrieval.csv}
 
\nextgroupplot[
nonmrlx,
toprow,
noylabels,
title={Classification}, 
title style={font=\small, yshift=-6pt}]
\barsix{figs/multi_plot/plot_bar_NonMRL_Classification.csv}
 
\nextgroupplot[
  nonmrlx,
  toprow,
  noylabels,
  title        = {Clustering},
  title style  = {font=\small, yshift=-6pt},
  legend to name = sharedbarlegend,
  legend style   = {font=\small, legend columns=6, column sep=5pt},
]

\addplot+[GeoPresStyle] table[x=pct_retained, y=GeoPres, col sep=comma]{figs/multi_plot/plot_bar_NonMRL_Clustering.csv};
\addlegendentry{GeoPres (Ours)}

\addplot+[RandSelStyle] table[x=pct_retained, y=random_selection, col sep=comma]{figs/multi_plot/plot_bar_NonMRL_Clustering.csv};
\addlegendentry{Random Selection}

\addplot+[RandProjStyle] table[x=pct_retained, y=random_projection, col sep=comma]{figs/multi_plot/plot_bar_NonMRL_Clustering.csv};
\addlegendentry{Random Projection}

\addplot+[AEStyle] table[x=pct_retained, y=autoencoder, col sep=comma]{figs/multi_plot/plot_bar_NonMRL_Clustering.csv};
\addlegendentry{Autoencoder}

\addplot+[PCAStyle] table[x=pct_retained, y=pca, col sep=comma]{figs/multi_plot/plot_bar_NonMRL_Clustering.csv};
\addlegendentry{PCA}

\addplot+[TruncStyle] table[x=pct_retained, y=truncation, col sep=comma]{figs/multi_plot/plot_bar_NonMRL_Clustering.csv};
\addlegendentry{Truncation}
 
\nextgroupplot[
  mrlx,
  xlabel={Dims.\ Retained (\%)},
  xlabel style={font=\scriptsize, yshift=2pt},
]
\barsix{figs/multi_plot/plot_bar_MRL_STS.csv}
 
\nextgroupplot[
  mrlx,
  noylabels,
  xlabel={Dims.\ Retained (\%)},
  xlabel style={font=\scriptsize, yshift=2pt},
]
\barsix{figs/multi_plot/plot_bar_MRL_Retrieval.csv}
 
\nextgroupplot[
  mrlx,
  noylabels,
  xlabel={Dims.\ Retained (\%)},
  xlabel style={font=\scriptsize, yshift=2pt},
]
\barsix{figs/multi_plot/plot_bar_MRL_Classification.csv}
 
\nextgroupplot[
  mrlx,
  noylabels,
  xlabel={Dims.\ Retained (\%)},
  xlabel style={font=\scriptsize, yshift=2pt},
]
\barsix{figs/multi_plot/plot_bar_MRL_Clustering.csv}
 
\end{groupplot}

\node[rotate=90, anchor=center, font=\small, align=center]
  at ($(group c1r1.west)!0.5!(group c1r2.west) + (-1cm, 0)$)
  {\shortstack{Score\\Retained (\%)}};

\node[rotate=0, anchor=center, font=\scriptsize]
  at ($(group c1r1.west) + (-0.8cm, 0)$) {\shortstack{Non\\MRL}};
  
\node[rotate=0, anchor=center, font=\scriptsize]
  at ($(group c1r2.west) + (-0.8cm, 0)$) {MRL};
 
\node[anchor=north] at
  ($(group c2r2.south)!0.5!(group c3r2.south) + (-0.2cm,-1cm)$)
  {\pgfplotslegendfromname{sharedbarlegend}};
 
\end{tikzpicture}
      \vspace{-10pt}
      \caption{Fine-grained task performance (\% retention, $y$-axis) of dimensionality reduction methods across degrees of reduction ($x$-axes). Top/bottom row: average over backbones without/with MRL training. Because backbones differ in native output dimensionality but are reduced to a shared set of target dimensions, each retention ratio is reached by only a subset of the backbones in a row (see Appendix~\ref{backbone_ratios}).}
      \label{fig:task-backbone-overview}
    \end{figure*}
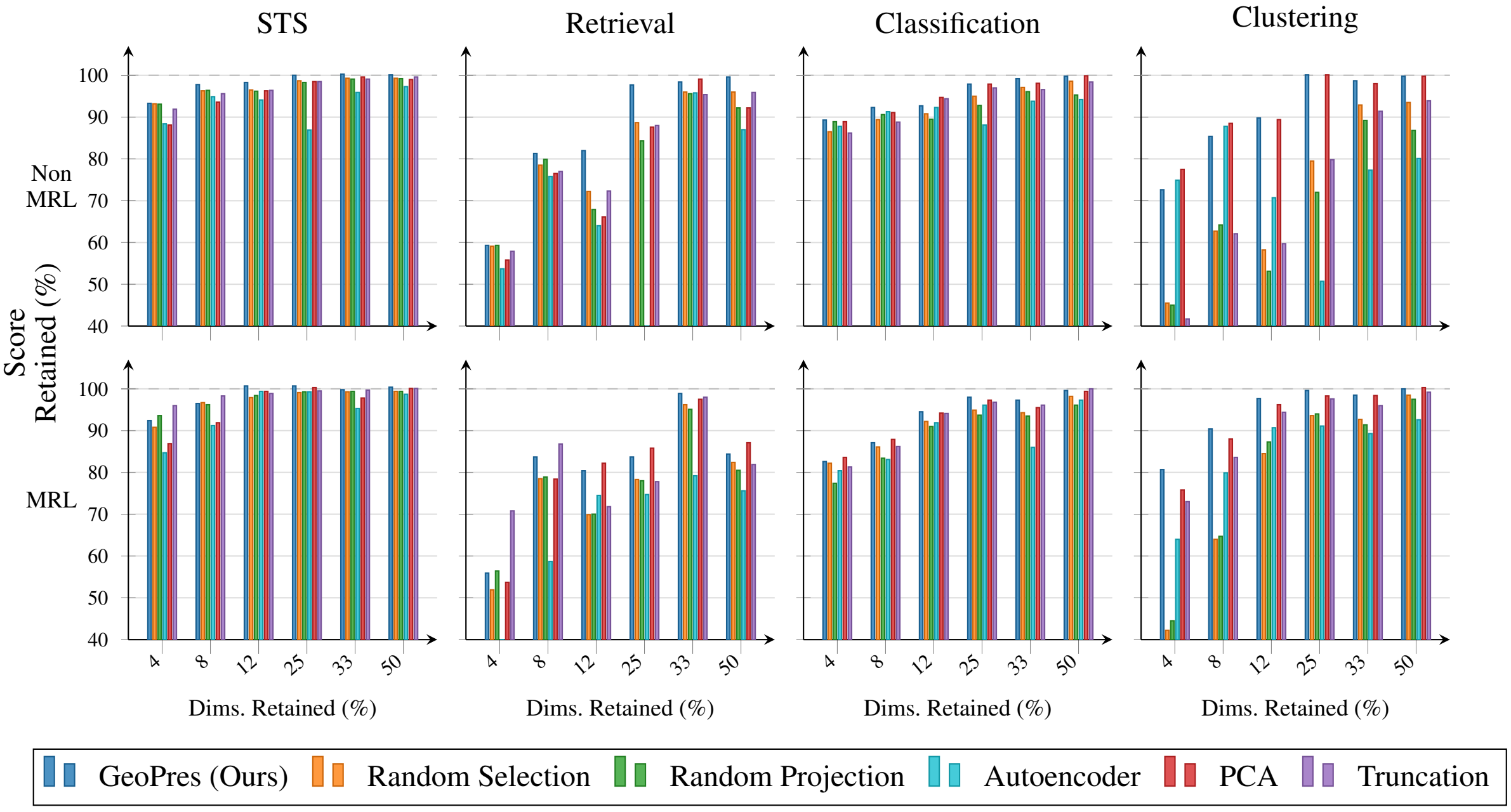

\section{Main Results}\label{sec:main_results}    
    \paragraph{Overall NLP Task Performance.} First, we ask the following question: \emph{Across all tested backbones, which dimensionality reduction method works best?} Figure~\ref{fig:average_methods_plot} illustrates the mean normalized MTEB score retained by each method as a function of the ratio of dimensions kept. The plot shows that \method (blue line) consistently achieves the highest average retention across nearly all compression ratios, while PCA remains a competitive and consistent baseline. Random projection, random selection, and the autoencoder underperform, with the latter showing substantial training instability.

    To further analyze the results, Figure~\ref{fig:scatter_plot} presents a scatter plot where each point represents a specific configuration of backbone, method, and dimension-retention ratio. This visualization highlights two key insights. First, the superiority of \method is not driven by a single backbone; blue markers (\method) consistently occupy the upper envelope of the distribution across all backbones. Second, the plot reveals the sensitivity of non-MRL backbones (Jina and MPNet) to truncation. For these models, truncation scores often fall below those of random selection or random projection at low ratios, confirming that without MRL training, the leading dimensions do not necessarily contain the most semantic information. Conversely, for MRL-trained backbones (mGTE and Qwen), truncation remains highly effective, yet \method still manages to extract marginal but consistent gains, despite its fewer dependencies.

        \paragraph{Fine-grained Results.} Figure~\ref{fig:task-backbone-overview} gives a fine-grained overview of individual tasks, split by backbones with and without MRL training. For most dimensionalities, \method outperforms all other methods. This also holds for MRL-trained backbones, suggesting MRL may not always be the best strategy, despite its popularity. We observe strong robustness for MRL, particularly at lower dimensions in retrieval. For all other tasks, \method tends to perform best on average.

\paragraph{Significance Test.} To assess whether our simple \method is significantly preferable to other tested post-hoc methods, we conduct a Paired Bootstrap Test (10{,}000 iterations) across individual datasets within each MTEB task category, followed by a Benjamini-Hochberg False Discovery Rate (FDR) correction \citep{benjamini1995controlling} to account for multiple comparisons. Detailed per-task-group results are reported in Table~\ref{tab:bootstrap_significance} (Appendix~\ref{sec:bootstrap_significance}).

Our analysis confirms that \textbf{\method yields statistically significant improvements} (p$<$0.05) over Autoencoder, Random Projection, and Random Selection in all configurations where a significant difference was detected. Out of those configurations where a statistically significant difference exists, \method significantly outperforms PCA and Truncation in 90.7\% of cases.

\section{Analysis}\label{sec:analysis}

\paragraph{Intrinsic Metrics and Downstream Performance.}
Differences between reduction methods raise a geometric question:
\textit{Can we predict downstream task performance from how points are arranged in the reduced space?} 

Answering this question could provide valuable insights into the relationship between geometric fidelity and downstream task utility. If certain spatial properties strongly correlate with extrinsic performance on MTEB tasks, we could use this information as a fast proxy for costly extrinsic benchmarking, and, more importantly, validate whether our design choices for the loss function are well-aligned with downstream task requirements.

To investigate this relationship, we compute the Spearman correlation coefficient between the average MTEB score and three intrinsic preservation metrics across all dimensionality reduction methods and target dimensions, computed on the held-out test set described in Appendix~\ref{optimizer_details}. The metrics are \textit{Euclidean distance preservation}, \textit{cosine similarity preservation} (Angle), and \textit{cosine similarity rank preservation}\footnote{We adopt a \textit{local} variant for computational tractability, computing the per-row rank correlation and averaging across all points.} (Spearman), as described in Equation~\eqref{eq:definition_of_loss} and Section~\ref{sec:alternative_loss_functions}, respectively.

\begin{table}
\centering
\renewcommand{\arraystretch}{0.9}
\adjustbox{max width=\linewidth}{
\begin{tabular}{lcc}
\toprule
\textbf{Intrinsic Metric} & \textbf{Spearman $\rho$} & \textbf{$p$-value} \\
\midrule
Rank preservation  & $0.9360$ & $< 10^{-55}$ \\
Distance preservation & $0.4954$ & $< 10^{-9}$ \\
Angle preservation & $0.6292$ & $< 10^{-14}$ \\
\bottomrule
\end{tabular}}
\caption{Spearman correlation between intrinsic metrics and average MTEB score. 
}
\label{tab:intrinsic_extrinsic_correlation}
\end{table}

The results are shown in Table~\ref{tab:intrinsic_extrinsic_correlation}, which reveals a striking result: the Spearman Rank (Table: Rank preservation) on pairwise cosine similarities exhibits an exceptionally strong correlation with average MTEB performance ($\rho = 0.9360$, $p < 10^{-55}$). This correlation is both statistically significant and practically meaningful. Note that $\rho$ measures monotonic association, not variance explained.

Based on this insight, we tried directly optimizing a differentiable Spearman rank objective computed over the cosine-similarity matrices with the PyTorch sort package \citep{blondel2020fast}. However, it shows slightly inferior MTEB results compared to our main method based on Euclidean distance preservation (Section~\ref{sec:alternative_loss_functions}). We suspect this gap is partly attributable to optimization details and not a contradiction of the correlation result: explicit hyperparameter tuning tailored to the Spearman Rank Loss may yield higher performance.

Nevertheless, given the strong correlation between rank preservation and MTEB performance, intrinsic evaluation using Spearman Rank Loss could serve as a computationally efficient proxy for extrinsic benchmarking during method development. Computing Spearman Rank Loss on a small validation set requires only the precomputed embeddings and takes seconds, whereas full MTEB evaluation requires running multiple downstream tasks and can take hours or days depending on the backbone model. Hence, we suggest that observing the internal rankings of embedding similarities may lead to good model development, but it should not be directly optimized without further exploration.

\paragraph{Cross-lingual Generalization.} Our proposed method is general and makes few assumptions about the training data, working directly on the abstract representation space. However, since we trained on representations generated from monolingual English data, one might wonder if the reduction generalizes to other languages. For this experiment, we use the multilingual AmazonReviews classification dataset~\citep{keung2020amazon}. 

For each non-English language, and given a target (``low'') dimension, we define retention as follows. First, we compute the accuracy of the original (high-dimensional) backbone model in the given language. Second, we compute the accuracy of the reduced model in the same language, but for the target dimension.
The retention ratio $R^{\mathrm{lang}}_{\mathrm{dim}}$ is the dimension-reduced-model accuracy divided by the original-backbone accuracy. We then compute the retention delta relative to English: $\Delta^{\mathrm{lang}}_{\mathrm{dim}} = R^{\mathrm{lang}}_{\mathrm{dim}} - R^{\mathrm{EN}}_{\mathrm{dim}}$.

Table~\ref{tab:multilingual_retention} shows the retention delta $\Delta^{\mathrm{lang}}_{\mathrm{dim}}$ (non-English minus English) for both multilingual backbones. We observe that non-English languages are not disadvantaged: at low dimensions, performance tends to be preserved slightly better than English, and the gap narrows to near zero as dimensionality increases. This pattern holds across both backbones and all five non-English languages.

In sum, in this experiment we find no evidence that English-only training harms retention for the tested non-English languages.

\begin{table}[t]
\centering
\small
\renewcommand{\arraystretch}{0.9}
\setlength{\tabcolsep}{3pt}
\begin{adjustbox}{width=\linewidth}
\begin{tabular}{lrrrrrr}
\toprule
\textbf{Backbone} & \textbf{Dim} & \textbf{de} & \textbf{es} & \textbf{fr} & \textbf{ja} & \textbf{zh} \\
\midrule
\multirow{5}{*}{mGTE} & 2   & +0.085 & +0.048 & +0.104 & +0.142 & +0.221 \\
                      & 32  & +0.061 & +0.058 & +0.065 & +0.071 & +0.110 \\
                      & 64  & +0.007 & +0.013 & +0.019 & +0.010 & +0.016 \\
                      & 128 & +0.031 & +0.018 & +0.023 & +0.019 & +0.017 \\
                      & 256 & +0.013 & +0.011 & +0.009 & +0.012 & +0.010 \\
\midrule
\multirow{6}{*}{Qwen} & 2   & +0.062 & +0.077 & +0.098 & +0.080 & +0.239 \\
                       & 32  & +0.024 & +0.048 & +0.045 & +0.018 & +0.074 \\
                       & 64  & +0.044 & +0.048 & +0.053 & +0.038 & +0.065 \\
                       & 128 & +0.008 & +0.006 & +0.016 & +0.003 & +0.028 \\
                       & 256 & -0.007 & -0.001 & +0.005 & +0.002 & +0.004 \\
                       & 512 & -0.003 & +0.001 & 0.000 & -0.004 & -0.002 \\
\bottomrule
\end{tabular}
\end{adjustbox}
\caption{Retention $\Delta^{\mathrm{lang}}_{\mathrm{dim}}$ on AmazonReviews classification. Positive values suggest better performance preservation than English.}
\label{tab:multilingual_retention}
\end{table}

\paragraph{Edge Case: Two Dimensions.} Two-dimensional embeddings are an extreme case of dimensionality reduction.
Nevertheless, such extreme reductions are often used to visualize text embeddings, hence we include this case in our study.  

\begin{table}[t]
\centering
\small
\setlength{\tabcolsep}{4pt}
\begin{tabular}{llccccc}
\toprule
\textbf{} & \textbf{Method} & \textbf{MTEB} & \textbf{STS} & \textbf{Retr.} & \textbf{Class.} & \textbf{Clust.} \\
\midrule
  & \method & 0.343 & 0.342 & 0.000 & 0.701 & \textbf{0.293} \\
  & Rand.\ Sel. & 0.327 & 0.392 & 0.000 & \textbf{0.705} & 0.132 \\
  & Rand.\ Proj. & 0.333 & \textbf{0.453} & 0.000 & 0.680 & 0.098 \\
  \rot{\rlap{~mGTE}}
  & Autoencoder & -- & -- & -- & -- & -- \\
  & PCA & \textbf{0.355} & 0.394 & 0.000 & 0.703 & 0.272 \\
  & Truncation & 0.348 & 0.441 & 0.000 & 0.699 & 0.169 \\
\midrule
  & \method & 0.367 & 0.364 & \textbf{0.001} & 0.751 & \textbf{0.299} \\
  & Rand.\ Sel. & 0.345 & 0.385 & 0.000 & 0.766 & 0.123 \\
  & Rand.\ Proj. & 0.358 & 0.396 & \textbf{0.001} & \textbf{0.794} & 0.135 \\
  \rot{\rlap{~Jina}}
  & Autoencoder & -- & -- & -- & -- & -- \\
  & PCA & \textbf{0.379} & \textbf{0.417} & 0.000 & 0.746 & 0.277 \\
  & Truncation & 0.334 & 0.361 & 0.000 & 0.745 & 0.135 \\
\midrule
  & \method & 0.364 & 0.348 & 0.000 & \textbf{0.733} & \textbf{0.348} \\
  & Rand.\ Sel. & 0.336 & 0.406 & 0.000 & 0.717 & 0.141 \\
  & Rand.\ Proj. & 0.341 & 0.416 & 0.000 & 0.728 & 0.137 \\
    \rot{\rlap{~Qwen}}
  & Autoencoder & 0.330 & 0.425 & 0.000 & 0.654 & 0.161 \\
  & PCA & \textbf{0.374} & 0.407 & \textbf{0.001} & 0.731 & 0.311 \\
  & Truncation & 0.336 & \textbf{0.430} & 0.000 & 0.665 & 0.171 \\
\midrule
  & \method & \textbf{0.379} & 0.393 & 0.001 & 0.811 & \textbf{0.263} \\
  & Rand.\ Sel. & 0.366 & \textbf{0.461} & 0.001 & 0.776 & 0.130 \\
  & Rand.\ Proj. & 0.360 & 0.442 & 0.001 & 0.787 & 0.119 \\
  & Autoencoder & 0.342 & 0.335 & 0.001 & 0.788 & 0.202 \\
        \rot{\rlap{~~MPNet}}
  & PCA & 0.376 & 0.386 & 0.001 & \textbf{0.819} & 0.249 \\
  & Truncation & 0.359 & 0.400 & 0.001 & 0.810 & 0.154 \\
\bottomrule
\end{tabular}
\caption{MTEB score retention for the edge case of 2 dimensions across all backbones and methods. Autoencoder failed to converge for the mGTE and Jina backbones.}
\label{tab:2d_results}
\end{table}

Table~\ref{tab:2d_results} reports the normalized MTEB scores at two dimensions across all four backbones and methods. We see that performance collapses dramatically across all methods: even the strongest configurations retain only around 35--38\% of the original MTEB score.  
Classification performance is mostly well retained, ranging from roughly 65\% to 82\% of the original scores, consistent with the findings of \citet{tsukagoshi-sasano-2025-redundancy}. However, the retrieval scores are effectively zero across all methods. 

Generally, \method and PCA appear as the most robust methods at this extreme, consistently occupying the top positions across backbones. 
The autoencoder, on the other hand, fails to converge for Jina and mGTE entirely, and underperforms otherwise.
    
\section{Discussion and Conclusions}

\paragraph{Practical Recommendations for Embedding Compression.}
Our results suggest several practical guidelines for selecting dimensionality reduction methods for modern embedding systems.

\begin{enumerate}[topsep=0pt,itemsep=-1ex,partopsep=1ex,parsep=1ex]
    \item \method is a simple, linear, post-hoc geometry-preserving method that performs consistently across embedding backbones and target dimensions and outperforms all baselines significantly on average. Across most settings and tasks, \method reduces dimensionality by 75\% with \textit{minimal} performance loss; for some tasks, such as STS and Clustering, score retention of up to 100\% can be achieved. 
    \item The truncation method is particularly effective when the embedding model is explicitly trained with MRL and the target dimensionality matches a dimension supported during MRL training. If not, it often leads to weaker retention.
    \item Random selection \citep{takeshita-etal-2025-randomly} and random projection \citep{bingham2001random} are computationally cheap and often effective. However, along with the Autoencoder (that additionally proved hard to optimize), we find that they consistently underperform all other approaches. Specifically, random projection is more robust at very low dimensions, random selection more competitive at moderate and high ones.  
    PCA is a strong non-neural, linear baseline, especially at very low dimensions and for clustering, but \method overall wins significantly.
\end{enumerate}

\paragraph{Geometric Structure and Embedding Utility.}
Beyond the empirical comparison of reduction techniques, our results offer two broader insights into embedding compression.

\begin{enumerate}[topsep=0pt,itemsep=-1ex,partopsep=1ex,parsep=1ex]
    \item The ability to preserve \textit{similarity rankings} correlates strongly with the measured downstream task performance, whereas distance and angle preservation exhibit lower correlation. This suggests that rank-based intrinsic metrics may serve as proxies for downstream evaluation when developing compression methods, potentially providing meaningful estimates of quality at a fraction of the normal evaluation cost.
    \item 2D reductions, though common for visualizing documents and clusters, should be interpreted with great caution: our results show they cannot be achieved without severe loss of representational information.
\end{enumerate}

\section*{Limitations}

Although each individual training run requires only about 10 minutes on consumer hardware, our experiments required substantial computational resources because we varied multiple factors, including embedding model, dimensionality reduction technique, target dimensionality, and NLP task. This large-scale experimentation allowed us to derive general conclusions and recommendations. Nevertheless, our study is not exhaustive, and certain target dimensionalities, backbone models, or task settings such as multi-hop reasoning and long document retrieval may exhibit different patterns.

Our projection models are trained on English C4 data. Although our cross-lingual experiment suggests that this does not harm retention on AmazonReviews classification for the tested multilingual backbones, this result may not generalize to all languages, domains, or tasks. Specialized corpora, such as historical, biomedical, or legal text, may induce different embedding-space geometry.

\section*{Acknowledgments}
This research was supported by:
\begin{itemize}
    \item \textbf{AM, SC, JO:} Swiss National Science Foundation (SNSF grant 213585) and Luxembourg National Research Fund (FNR grant 17498891) under the \textit{Impresso II} project.
    \item \textbf{JO:} SNSF grant 245634---\textit{CREST-AI} project.
    \item \textbf{MH:} SNSF grant 209413---\textit{ProPoS} project.
    \item \textbf{BP:} EU Horizon Europe programme MSCA PF RAVIOLI (No.~101205297).
\end{itemize}

\noindent We further thank reviewers for their helpful comments.
        
\bibliography{custom}

\clearpage
\appendix

\section{Appendix}\label{sec:appendix}
    \subsection{Alternative Loss Functions}\label{sec:alternative_loss_functions}
    We evaluate two alternative loss functions to validate our choice of Euclidean distance preservation as the primary training objective. Comprehensive experiments were conducted using the mGTE and Jina backbones, which span both MRL-trained and non-MRL configurations. Hyperparameters and training budget in these experiments remain the same as in the main experiments, but due to computational constraints, we did not extend these experiments to the remaining backbones. After identifying the best-performing configuration through this ablation study, we adopted it as the primary method throughout this work (Equation~\eqref{eq:definition_of_loss}).

        \subsubsection{Cosine Similarity Preservation}\label{sec:cosine_similarity_loss}
        As an alternative to preserving Euclidean distances, we experimented with
        directly preserving pairwise cosine similarities. Given a batch
        $\mathcal{B} = \{y_1, y_2, \dots, y_m\} \subseteq \mathbb{R}^n$, we first
        $\ell_2$-normalize both the high- and low-dimensional embeddings, and
        compute the corresponding similarity matrices $S$ and
        $S^{f}$, where $s_{i,j} = \langle \tilde{y}_i, \tilde{y}_j \rangle$
        and $\tilde{y}$ denotes the normalized vector. The loss is then defined as
        the mean squared error over the upper-triangular entries:
        \begin{equation}
            \mathcal{L}_{\mathrm{cos}} = \frac{1}{\binom{m}{2}}
            \sum_{i < j} \left( s_{i,j} - s_{i,j}^{f} \right)^2 .
        \end{equation}
        
        \subsubsection{Spearman Rank Preservation}
        We also explored optimizing directly for rank-order preservation of
        pairwise similarities, rather than their absolute values. Using the
        differentiable soft ranking operator of Blondel et
        al.~\citeyearpar{blondel2020fast}, we compute a smooth approximation of
        Spearman's $\rho$ between the upper-triangular entries of $S$
        and $S^{f}$.\footnote{We adopt a \textit{local} variant as described in Section~\ref{sec:analysis}.} The loss is defined as
        $\mathcal{L}_{\mathrm{spr}} = 1 - \rho$, where $\rho$ is the differentiable
        Spearman correlation.
        
        \subsubsection{Comparison against Main Method}
        Similarly to Section~\ref{sec:experiments}, we evaluate on MTEB, reporting (now non-normalized) scores across STS, Retrieval, Classification, and Clustering tasks.
        
        Tables~\ref{tab:alt_losses_extrinsic_gte}
        and~\ref{tab:alt_losses_extrinsic_jina} present the MTEB evaluation
        results comparing all alternative loss function variants against the loss function used in our main method (positional loss). The latter achieves the highest
        MTEB performance across most configurations, confirming our selection of this
        variant as our main method.
        
        \begin{table}[t]
        \centering
        \resizebox{\linewidth}{!}{%
        \begin{tabular}{lrrrrr}
        \toprule
        \textbf{Method} & \textbf{MTEB} & \textbf{AVG STS} & \textbf{AVG Retr.}
          & \textbf{AVG Class.} & \textbf{AVG Clust.} \\
        \midrule
        \multicolumn{6}{l}{\textbf{Dim = 32}} \\
        \midrule
        Angular           & 0.517 & 0.749 & 0.343 & 0.547 & 0.431 \\
        Spearman          & 0.511 & 0.749 & 0.325 & 0.553 & 0.418 \\
        Positional & \textbf{0.527} & \textbf{0.771} & \textbf{0.349} & \textbf{0.555} & \textbf{0.433} \\
        \midrule
        \multicolumn{6}{l}{\textbf{Dim = 64}} \\
        \midrule
        Angular           & 0.592 & 0.794 & 0.508 & 0.581 & \textbf{0.485} \\
        Spearman          & 0.580 & 0.787 & 0.479 & 0.579 & 0.476 \\
        Positional & \textbf{0.600} & \textbf{0.805} & \textbf{0.523} & \textbf{0.585} & \textbf{0.485} \\
        \midrule
        \multicolumn{6}{l}{\textbf{Dim = 128}} \\
        \midrule
        Angular           & 0.634 & 0.821 & 0.592 & 0.608 & \textbf{0.516} \\
        Spearman          & 0.625 & 0.813 & 0.576 & 0.601 & 0.510 \\
        Positional & \textbf{0.637} & \textbf{0.823} & \textbf{0.595} & \textbf{0.618} & 0.512 \\
        \midrule
        \multicolumn{6}{l}{\textbf{Dim = 256}} \\
        \midrule
        Angular           & \textbf{0.658} & \textbf{0.834} & \textbf{0.621} & 0.647 & 0.529 \\
        Spearman          & 0.655 & 0.831 & 0.618 & 0.637 & \textbf{0.532} \\
        Positional & \textbf{0.658} & 0.833 & 0.618 & \textbf{0.654} & 0.528 \\
        \bottomrule
        \end{tabular}}
        \caption{Extrinsic evaluation: alternative loss functions for
          mGTE. Higher is better.}
        \label{tab:alt_losses_extrinsic_gte}
        \end{table}
        
        \begin{table}[t]
        \centering
        \resizebox{\linewidth}{!}{%
        \begin{tabular}{lrrrrr}
        \toprule
        \textbf{Method} & \textbf{MTEB} & \textbf{AVG STS} & \textbf{AVG Retr.}
          & \textbf{AVG Class.} & \textbf{AVG Clust.} \\
        \midrule
        \multicolumn{6}{l}{\textbf{Dim = 32}} \\
        \midrule
        Angular           & \textbf{0.500} & 0.758 & \textbf{0.310} & 0.566 & \textbf{0.366} \\
        Spearman          & 0.495 & 0.754 & 0.304 & \textbf{0.572} & 0.350 \\
        Positional & 0.498 & \textbf{0.761} & \textbf{0.310} & 0.561 & 0.359 \\
        \midrule
        \multicolumn{6}{l}{\textbf{Dim = 64}} \\
        \midrule
        Angular           & \textbf{0.566} & 0.794 & 0.464 & \textbf{0.593} & 0.414 \\
        Spearman          & 0.565 & 0.789 & 0.462 & 0.585 & \textbf{0.422} \\
        Positional & 0.562 & \textbf{0.797} & \textbf{0.465} & 0.581 & 0.407 \\
        \midrule
        \multicolumn{6}{l}{\textbf{Dim = 128}} \\
        \midrule
        Angular           & 0.599 & 0.808 & 0.536 & \textbf{0.614} & 0.437 \\
        Spearman          & \textbf{0.608} & 0.809 & 0.552 & 0.612 & \textbf{0.458} \\
        Positional & \textbf{0.608} & \textbf{0.811} & \textbf{0.554} & 0.613 & 0.454 \\
        \midrule
        \multicolumn{6}{l}{\textbf{Dim = 256}} \\
        \midrule
        Angular           & \textbf{0.614} & \textbf{0.812} & 0.565 & \textbf{0.626} & \textbf{0.453} \\
        Spearman          & \textbf{0.614} & \textbf{0.812} & \textbf{0.566} & \textbf{0.626} & 0.451 \\
        Positional & \textbf{0.614} & \textbf{0.812} & 0.565 & 0.625 & \textbf{0.453} \\
        \bottomrule
        \end{tabular}}
        \caption{Extrinsic evaluation: alternative loss functions for
          Jina. Higher is better.}
        \label{tab:alt_losses_extrinsic_jina}
        \end{table}
        
        Overall, the extrinsic evaluation results confirm that the
        distance-preserving (positional) loss is the most effective training
        objective among all variants tested. While optimizing for cosine
        similarity or rank-order preservation seems like the desired objective intuitively, the results disagree.

        \subsection{Backbone Output Dimensionality and Retention Ratios}\label{backbone_ratios}
        Table~\ref{tab:dims_ratio} reports, for each backbone model, the native output embedding dimensionality and the percentage of dimensions retained when reducing to each of the evaluated target dimensions (512, 256, 128, 64, 32, and 2). Because the four backbones differ in their native output size---ranging from 512 (Jina) to 1024 (Qwen)---an identical target dimension corresponds to a different compression ratio for each model. For instance, reducing to 128 dimensions retains 25\% of Jina's original embedding but only 12.5\% of Qwen's. This distinction is important when interpreting downstream performance: models with larger native dimensionality are subject to more aggressive compression at a given target dimension, which should be taken into account when comparing results across backbones at the same nominal dimension.
        
        \begin{table}[t]
        \centering
        \footnotesize
        \setlength{\tabcolsep}{4pt}
        \resizebox{\columnwidth}{!}{
            \begin{tabular}{l c c c c c c c}
            \toprule
            \multirow{2}{*}{\textbf{Model}} & \multirow{2}{*}{\textbf{Out. Dim.}} & \multicolumn{6}{c}{\textbf{\% Dim. Retained}} \\
            \cmidrule(lr){3-8}
             & & 512 & 256 & 128 & 64 & 32 & 2 \\
            \midrule
            Jina  & 512  & -- & 50.00 & 25.00 & 12.50 & 6.25 & 0.39 \\
            MPNet & 768  & --     & 33.33 & 16.67 & 8.33  & 4.17 & 0.26 \\
            mGTE  & 768  & --     & 33.33 & 16.67 & 8.33  & 4.17 & 0.26 \\
            Qwen  & 1024 & 50.00  & 25.00 & 12.50 & 6.25  & 3.13 & 0.20 \\
            \bottomrule
            \end{tabular}
        }
        \caption{Output dimensionality and percentage of dimensions retained at each evaluated target dimension for the four backbone models. A dash (--) indicates that the target dimension was not evaluated for that model.}
        \label{tab:dims_ratio}
        \end{table}

    \subsection{Optimization Details} \label{optimizer_details}

    We optimize the parameters using the AdamW optimizer~\citep{loshchilov2017decoupled} with a learning rate of $10^{-2}$ and a weight decay of $0.1$. Training is conducted with a large batch size of 20{,}000 points (drawn uniformly at random from the training set) to ensure that the pairwise distance matrix captures a broad approximation of the global geometric structure in every step. We employ a linear learning rate scheduler with a warmup ratio of $0.1$ and train for a total of 10 epochs. Early stopping with a patience of 3 evaluation steps is used to prevent overfitting, restoring the checkpoint with the lowest validation loss.

    For validation and testing, we evaluate on two batches of 10{,}000 paraphrase pairs,\footnote{Dataset: \url{https://hf.co/datasets/agentlans/sentence-paraphrases}} ensuring coverage of both similar and unrelated texts. This choice, however, is largely optional: any sufficiently large random sample of texts naturally yields a broad variety of pairwise relationships in the embedding space, as a large heterogeneous corpus inherently spans a wide range of semantic similarities.
    
        \subsection{Bootstrap Significance Tests}\label{sec:bootstrap_significance}
        We complement the aggregate significance analysis of Section~\ref{sec:main_results} with the full paired bootstrap results. For each backbone, target dimension, and MTEB task group, \method is compared against each baseline with a paired bootstrap test over 10{,}000 resamples of the individual datasets within the task group (Section~\ref{sec:extrinsic_evaluation}). A comparison
        is counted as a win or a loss for \method only when the Benjamini-Hochberg FDR-adjusted $p$-value~\citep{benjamini1995controlling} is below $0.05$; all remaining comparisons are marked as non-significant. Per task group and baseline there are 17 backbone--dimension configurations (four backbones with four target dimensions each, plus Qwen with an additional 512-dimensional configuration), yielding a total of 340 paired tests ($4$ task groups $\times$ $5$ baselines $\times$ $17$ configurations). The last column reports, among the comparisons with a significant difference, the percentage won by \method.

        \begin{table*}[ht]
        \centering
        \small
        \setlength{\tabcolsep}{4pt}
        \renewcommand{\arraystretch}{0.95}
        \begin{tabular}{llccccc}
        \toprule
        \textbf{Task} & \textbf{Baseline} & \textbf{\method Wins}
          & \textbf{Baseline Wins} & \textbf{Non-Sig.} & \textbf{Total}
          & \textbf{\% Sig. won by \method} \\
        \midrule
        \multirow{5}{*}{STS}
          & Autoencoder & 16 & 0 & 1 & 17 & 100.0 \\
          & PCA & 16 & 0 & 1 & 17 & 100.0 \\
          & Random Projection & 13 & 0 & 4 & 17 & 100.0 \\
          & Random Selection & 12 & 0 & 5 & 17 & 100.0 \\
          & Truncation & 11 & 2 & 4 & 17 & 84.6 \\
        \midrule
        \multirow{5}{*}{Retrieval}
          & Autoencoder & 17 & 0 & 0 & 17 & 100.0 \\
          & PCA & 11 & 2 & 4 & 17 & 84.6 \\
          & Random Projection & 12 & 0 & 5 & 17 & 100.0 \\
          & Random Selection & 14 & 0 & 3 & 17 & 100.0 \\
          & Truncation & 11 & 2 & 4 & 17 & 84.6 \\
        \midrule
        \multirow{5}{*}{Classification}
          & Autoencoder & 13 & 0 & 4 & 17 & 100.0 \\
          & PCA & 4 & 2 & 11 & 17 & 66.7 \\
          & Random Projection & 12 & 0 & 5 & 17 & 100.0 \\
          & Random Selection & 6 & 0 & 11 & 17 & 100.0 \\
          & Truncation & 4 & 0 & 13 & 17 & 100.0 \\
        \midrule
        \multirow{5}{*}{Clustering}
          & Autoencoder & 15 & 0 & 2 & 17 & 100.0 \\
          & PCA & 8 & 0 & 9 & 17 & 100.0 \\
          & Random Projection & 17 & 0 & 0 & 17 & 100.0 \\
          & Random Selection & 17 & 0 & 0 & 17 & 100.0 \\
          & Truncation & 13 & 0 & 4 & 17 & 100.0 \\
        \midrule
        \multirow{5}{*}{Overall}
          & Autoencoder & 61 & 0 & 7 & 68 & 100.0 \\
          & PCA & 39 & 4 & 25 & 68 & 90.7 \\
          & Random Projection & 54 & 0 & 14 & 68 & 100.0 \\
          & Random Selection & 49 & 0 & 19 & 68 & 100.0 \\
          & Truncation & 39 & 4 & 25 & 68 & 90.7 \\
        \bottomrule
        \end{tabular}
        \caption{Paired bootstrap significance test of \method against each baseline (10{,}000 iterations, Benjamini--Hochberg FDR correction, $\alpha = 0.05$), per MTEB task group. ``\method Wins'' / ``Baseline Wins'' count only the comparisons with a significant difference in the respective direction; ``Non-Sig.'' counts the remaining (non-significant) comparisons.}
        \label{tab:bootstrap_significance}
        \end{table*}

        The results confirm the aggregate picture of Section~\ref{sec:main_results}: \method never loses a significant comparison against the autoencoder, random projection, or random selection in any task group. Against PCA and truncation, the significant losses are few (4 of 68 comparisons each): \method loses two comparisons to PCA in retrieval and two in classification, and two to truncation in STS and two in retrieval; the large majority of significant comparisons are still won by \method (90.7\% overall).
        
\subsection{The Johnson--Lindenstrauss Lemma}\label{sec:JL_lemma}

The theoretical motivation of \method\ (Section~\ref{sec:idea}) relies on the
randomized, sub-gaussian form of the Johnson--Lindenstrauss
lemma~\citep{johnson1984extensions,Vershynin_2018},
which we state here for completeness. The original formulation of
\citet{johnson1984extensions} is an existence result proved via a random
orthogonal projection; the version below, in which the map is an i.i.d.\
random matrix, is due to the later line of work cited above.

\begin{lemma}
Let $\varepsilon, \delta \in (0,1)$, let $X \subset \mathbb{R}^n$ with
$|X| = N \geq 2$, and let $W \in \mathbb{R}^{k \times n}$ have i.i.d.\
mean-zero entries of variance $\sigma^2$ and sub-gaussian norm at most
$K\sigma$. There is a constant $C = C(K)$ such that if
$k \geq C \varepsilon^{-2} \log(N/\delta)$, then with probability at least
$1 - \delta$,
\[
  (1-\varepsilon)\|u-v\|_2^2 \;\leq\; \tfrac{1}{k\sigma^2}\|Wu - Wv\|_2^2 \]\[
  \;\leq\; (1+\varepsilon)\|u-v\|_2^2
\]
for all $u, v \in X$. In particular, $W$ preserves all pairwise distances up
to the single global factor $\sqrt{k\sigma^2}$.
\end{lemma}

%

\begin{table*}[t]
\centering
\footnotesize
\setlength{\tabcolsep}{5pt}
\renewcommand{\arraystretch}{1.2}
\begin{tabular}{@{}
    >{\raggedright\arraybackslash\hangindent=0.8em\hangafter=1}p{0.20\textwidth}
    >{\raggedright\arraybackslash\hangindent=0.8em\hangafter=1}p{0.16\textwidth}
    >{\raggedright\arraybackslash}p{0.59\textwidth}@{}}
\toprule
\textbf{Dataset} & \textbf{Reference} & \textbf{Description} \\
\midrule
\multicolumn{3}{@{}l}{\textit{Semantic Textual Similarity (STS)}} \\
\addlinespace[2pt]
STS12 & \citet{agirre-etal-2012-semeval}
  & SemEval-2012 Task~6. Sentence pairs from paraphrase corpora (news text, video descriptions), machine translation evaluation data, and glosses of lexical resources, annotated with similarity scores from 0 to 5. \\ 
STS13 & \citet{agirre-etal-2013-sem}
  & *SEM 2013 shared task. Sentence pairs from news headlines and glosses of lexical resources, annotated with similarity scores from 0 to 5. \\ 
STS14 & \citet{agirre-etal-2014-semeval}
  & SemEval-2014 Task~10. Sentence pairs from news headlines, image descriptions, forum posts, tweets paired with news, and glosses of lexical resources, annotated with similarity scores from 0 to 5. \\ 
STS15 & \citet{agirre-etal-2015-semeval}
  & SemEval-2015 Task~2. Sentence pairs from news headlines, image descriptions, student answers, and discussion forums, annotated with similarity scores from 0 to 5. \\
STS16 & \citet{agirre-etal-2016-semeval}
  & SemEval-2016 Task~1. Sentence pairs from news headlines, plagiarism detection data, machine translation post-edits, and Q\&A forums, annotated with similarity scores from 0 to 5. \\
STSBenchmark & \citet{cer2017semeval}
  & A selection of the English data from the SemEval STS tasks of 2012--2017, covering image captions, news headlines, and user forums, annotated with similarity scores from 0 to 5. \\
SICK-R & \citet{marelli-etal-2014-sick}
  & Sentences Involving Compositional Knowledge. Sentence pairs derived from image and video descriptions, annotated with semantic relatedness scores from 1 to 5. \\
\midrule
\multicolumn{3}{@{}l}{\textit{Retrieval}} \\
\addlinespace[2pt]
QuoraRetrieval   & \citet{quora-question-pairs}
  & Duplicate-question retrieval built from the Quora Question Pairs data: given a question, the questions marked as its duplicates are to be retrieved. \\
HotpotQA & \citet{yang2018hotpotqa}
  & Multi-hop question answering over Wikipedia. As a retrieval task, the supporting Wikipedia passages are to be retrieved for each question. \\
DBPedia & \citet{hasibi2017dbpedia}
  & DBpedia-Entity~v2, a test collection for entity search: for keyword and natural-language queries, the relevant DBpedia entities are to be retrieved, with graded relevance judgments. \\
NQ & \citet{kwiatkowski2019nq}
  & Natural Questions. Queries issued by users to the Google search engine; the Wikipedia passages that answer them are to be retrieved. \\
MSMARCO & \citet{bajaj2016msmarco}
  & Passage retrieval for queries issued by users to the Bing search engine, over a collection of about 8.8M web passages. \\
ArguAna & \citet{wachsmuth2018arguana}
  & Counterargument retrieval: given an argument from an online debate portal, the best counterargument is to be retrieved. \\
\midrule
\multicolumn{3}{@{}l}{\textit{Classification}} \\
\addlinespace[2pt]
AmazonCounterfactual\allowbreak Classification & \citet{oneill2021counterfactual}
  & Sentences from Amazon product reviews, labeled for whether or not they contain a counterfactual statement. \\
AmazonPolarity\allowbreak Classification & \citet{mcauley2013amazon}
  & Amazon product reviews, labeled as positive or negative. \\
AmazonReviews\allowbreak Classification & \citet{keung2020amazon}
  & Multilingual Amazon Reviews Corpus. Product reviews in English, German, Spanish, French, Japanese, and Chinese, labeled with their star rating (1 to 5). Also used for the cross-lingual analysis in Table~\ref{tab:multilingual_retention}. \\
ImdbClassification & \citet{maas2011imdb}
  & Large Movie Review Dataset. Movie reviews from IMDb, labeled as positive or negative. \\
ToxicConversations\allowbreak Classification & \citet{jigsaw-unintended-bias-in-toxicity-classification}
  & Comments from the Civil Comments platform, released for the Jigsaw Unintended Bias in Toxicity Classification challenge and labeled as toxic or not toxic. \\ 
\midrule
\multicolumn{3}{@{}l}{\textit{Clustering}} \\
\addlinespace[2pt]
ArxivClusteringS2S & \citet{muennighoff-etal-2023-mteb}
  & Titles of arXiv papers, to be clustered by arXiv subject category. Constructed as part of MTEB. \\
RedditClustering & \citet{geigle2021tweac}
  & Titles of Reddit posts from 199 subreddits, to be clustered by subreddit. \\
StackExchange\allowbreak Clustering & \citet{geigle2021tweac}
  & Titles of posts from 121 StackExchange communities, to be clustered by community. \\
\bottomrule
\end{tabular}
\caption{Evaluation datasets (Section~\ref{sec:extrinsic_evaluation}), grouped by MTEB task category. Dataset names follow MTEB \citep{muennighoff-etal-2023-mteb} and correspond to the column headers of Tables~\ref{tab:raw_mteb_scores_1}--\ref{tab:raw_mteb_scores_4}.}
\label{tab:dataset_overview}
\end{table*}

        \subsection{Raw MTEB Scores}
        Previously, we reported normalized, average MTEB results (see Section~\ref{sec:extrinsic_evaluation}). For completeness and to enable direct comparison with other work that reports the original metrics, we include the corresponding non-normalized MTEB results in Tables~\ref{tab:raw_mteb_scores_1}--\ref{tab:raw_mteb_scores_4}. Here, RP denotes Random Projection, RS Random Selection, Trunc Truncation, AE Autoencoder, and \method our proposed method.

        \begin{table*}[t]
        \centering
        \tiny
        \setlength{\tabcolsep}{2.0pt}
        \renewcommand{\arraystretch}{0.9}
        \resizebox{\textwidth}{!}{%
        \begin{tabular}{@{}c >{\fontsize{5}{5}\selectfont}l *{21}{>{\centering\arraybackslash}p{2.7em}}@{}}
        \textbf{Dim}\rule{0pt}{4.0em} & \textbf{Method}
          & \diaghead{STS12} & \diaghead{STS13} & \diaghead{STS14} & \diaghead{STS15}
          & \diaghead{STS16} & \diaghead{STSBenchmark} & \diaghead{SICK-R}
          & \diaghead{QuoraRetrieval} & \diaghead{HotpotQA} & \diaghead{DBPedia}
          & \diaghead{NQ} & \diaghead{MSMARCO} & \diaghead{ArguAna}
          & \diaghead{AmazonCounterfactualClassification}
          & \diaghead{AmazonPolarityClassification}
          & \diaghead{AmazonReviewsClassification} & \diaghead{ImdbClassification}
          & \diaghead{ToxicConversationsClassification}
          & \diaghead{ArxivClusteringS2S} & \diaghead{RedditClustering}
          & \diaghead{StackExchangeClustering} \\
        \hline\hline
        \noalign{\vskip 0.4ex}
        \textbf{768} & \methodpad{--} & 0.7751 & 0.8555 & 0.8168 & 0.8894 & 0.8434 & 0.8646 & 0.7934 & 0.8801 & 0.6303 & 0.4011 & 0.5809 & 0.6751 & 0.5834 & 0.7155 & 0.8057 & 0.3993 & 0.7568 & 0.6831 & 0.4105 & 0.5577 & 0.6413 \\
        \hline
        \noalign{\vskip 0.4ex}
        \dimblock{256} & \methodpad{PCA}     & 0.752 & 0.824 & 0.788 & 0.873 & 0.821 & 0.844 & \textbf{0.807} & 0.875 & 0.610 & 0.393 & 0.569 & 0.651 & 0.562 & 0.652 & 0.780 & 0.389 & 0.720 & 0.669 & \textbf{0.405} & 0.551 & 0.627 \\
         & \methodpad{RP}      & 0.769 & 0.845 & 0.808 & 0.881 & \textbf{0.845} & 0.862 & 0.791 & 0.874 & 0.597 & 0.365 & 0.544 & 0.641 & 0.546 & 0.679 & 0.762 & 0.364 & 0.694 & 0.644 & 0.389 & 0.505 & 0.577 \\
         & \methodpad{RS}      & 0.772 & 0.855 & 0.812 & 0.881 & 0.836 & 0.857 & 0.787 & \textbf{0.878} & 0.605 & 0.371 & 0.559 & 0.640 & 0.557 & 0.680 & 0.750 & 0.373 & 0.705 & 0.660 & 0.395 & 0.513 & 0.583 \\
         & \methodpad{Trunc}      & \textbf{0.773} & \textbf{0.857} & \textbf{0.814} & 0.884 & 0.841 & 0.863 & 0.791 & 0.877 & 0.613 & 0.378 & 0.566 & \textbf{0.666} & 0.576 & \textbf{0.684} & 0.772 & 0.385 & 0.719 & 0.669 & 0.400 & 0.527 & 0.617 \\
         & \methodpad{AE}      & 0.722 & 0.815 & 0.758 & 0.840 & 0.814 & 0.826 & 0.786 & 0.841 & 0.398 & 0.227 & 0.446 & 0.510 & 0.550 & 0.593 & 0.695 & 0.357 & 0.643 & 0.603 & 0.368 & 0.499 & 0.570 \\
         & \methodpad{\method}      & \textbf{0.773} & 0.852 & 0.812 & \textbf{0.887} & 0.842 & \textbf{0.865} & 0.796 & 0.877 & \textbf{0.620} & \textbf{0.395} & \textbf{0.574} & 0.659 & \textbf{0.584} & 0.677 & \textbf{0.787} & \textbf{0.392} & \textbf{0.731} & \textbf{0.682} & 0.403 & \textbf{0.553} & \textbf{0.630} \\
        \hline
        \noalign{\vskip 0.4ex}
        \dimblock{128} & \methodpad{PCA}     & 0.729 & 0.801 & 0.759 & 0.852 & 0.803 & 0.821 & \textbf{0.803} & 0.862 & 0.551 & 0.347 & 0.536 & 0.603 & 0.541 & 0.609 & \textbf{0.742} & \textbf{0.375} & 0.682 & 0.631 & \textbf{0.395} & 0.527 & 0.605 \\
         & \methodpad{RP}      & 0.761 & 0.834 & 0.804 & 0.872 & 0.834 & 0.854 & 0.778 & 0.866 & 0.559 & 0.318 & 0.510 & 0.600 & 0.523 & 0.653 & 0.714 & 0.346 & 0.658 & 0.634 & 0.368 & 0.439 & 0.515 \\
         & \methodpad{RS}      & \textbf{0.774} & 0.849 & \textbf{0.805} & 0.871 & 0.824 & 0.845 & 0.786 & 0.869 & 0.559 & 0.337 & 0.512 & 0.607 & 0.533 & \textbf{0.661} & 0.717 & 0.345 & 0.682 & 0.634 & 0.368 & 0.454 & 0.499 \\
         & \methodpad{Trunc}      & 0.768 & \textbf{0.852} & \textbf{0.805} & \textbf{0.881} & \textbf{0.836} & \textbf{0.858} & 0.789 & \textbf{0.873} & \textbf{0.583} & 0.344 & 0.538 & 0.640 & 0.551 & 0.648 & 0.737 & 0.373 & \textbf{0.692} & 0.637 & 0.388 & 0.508 & 0.581 \\
         & \methodpad{AE}      & 0.735 & 0.821 & 0.762 & 0.847 & 0.819 & 0.833 & 0.790 & 0.844 & 0.423 & 0.247 & 0.462 & 0.533 & \textbf{0.562} & 0.592 & 0.690 & 0.356 & 0.639 & 0.614 & 0.374 & 0.504 & 0.580 \\
         & \methodpad{\method}      & 0.759 & 0.842 & 0.802 & 0.875 & 0.835 & 0.855 & 0.795 & 0.871 & \textbf{0.583} & \textbf{0.357} & \textbf{0.550} & \textbf{0.644} & \textbf{0.562} & 0.644 & 0.736 & 0.372 & 0.679 & \textbf{0.656} & 0.393 & \textbf{0.538} & \textbf{0.606} \\
        \hline
        \noalign{\vskip 0.4ex}
        \dimblock{64} & \methodpad{PCA}     & 0.697 & 0.771 & 0.724 & 0.826 & 0.774 & 0.789 & \textbf{0.786} & 0.837 & 0.399 & 0.238 & 0.449 & 0.508 & 0.511 & 0.593 & \textbf{0.717} & \textbf{0.365} & \textbf{0.665} & 0.615 & \textbf{0.368} & 0.480 & 0.569 \\
         & \methodpad{RP}      & 0.751 & 0.819 & 0.785 & 0.855 & 0.811 & 0.834 & 0.764 & 0.851 & 0.460 & 0.248 & 0.426 & 0.517 & 0.459 & 0.624 & 0.645 & 0.314 & 0.614 & 0.606 & 0.324 & 0.323 & 0.395 \\
         & \methodpad{RS}      & \textbf{0.765} & 0.820 & 0.781 & 0.856 & 0.810 & 0.831 & 0.778 & 0.853 & 0.454 & 0.244 & 0.417 & 0.511 & 0.465 & \textbf{0.641} & 0.678 & 0.320 & 0.626 & \textbf{0.628} & 0.318 & 0.341 & 0.370 \\
         & \methodpad{Trunc}      & \textbf{0.765} & \textbf{0.846} & \textbf{0.794} & \textbf{0.867} & \textbf{0.833} & \textbf{0.856} & 0.780 & \textbf{0.861} & \textbf{0.506} & \textbf{0.283} & \textbf{0.481} & \textbf{0.603} & 0.521 & 0.604 & 0.683 & 0.350 & 0.641 & 0.620 & 0.363 & 0.457 & 0.526 \\
         & \methodpad{AE}      & 0.686 & 0.767 & 0.710 & 0.821 & 0.788 & 0.792 & 0.760 & 0.793 & 0.202 & 0.124 & 0.279 & 0.336 & 0.469 & 0.590 & 0.659 & 0.342 & 0.614 & 0.586 & 0.331 & 0.438 & 0.517 \\
         & \methodpad{\method}      & 0.742 & 0.823 & 0.783 & 0.854 & 0.820 & 0.837 & 0.774 & 0.853 & 0.464 & 0.262 & 0.475 & 0.552 & \textbf{0.532} & 0.605 & 0.704 & 0.358 & 0.642 & 0.620 & \textbf{0.368} & \textbf{0.508} & \textbf{0.580} \\
        \hline
        \noalign{\vskip 0.4ex}
        \dimblock{32} & \methodpad{PCA}     & 0.644 & 0.725 & 0.674 & 0.796 & 0.742 & 0.741 & 0.752 & 0.780 & 0.180 & 0.109 & 0.258 & 0.278 & 0.408 & 0.585 & \textbf{0.675} & \textbf{0.348} & \textbf{0.621} & 0.582 & 0.320 & 0.404 & 0.497 \\
         & \methodpad{RP}      & 0.733 & 0.804 & 0.761 & 0.825 & 0.778 & 0.819 & 0.746 & 0.800 & 0.241 & 0.111 & 0.237 & 0.373 & 0.352 & 0.573 & 0.589 & 0.288 & 0.578 & 0.572 & 0.246 & 0.217 & 0.253 \\
         & \methodpad{RS}      & 0.729 & 0.755 & 0.724 & 0.821 & 0.757 & 0.779 & 0.736 & 0.790 & 0.210 & 0.098 & 0.227 & 0.314 & 0.306 & \textbf{0.598} & 0.651 & 0.313 & 0.616 & 0.586 & 0.245 & 0.216 & 0.218 \\
         & \methodpad{Trunc}      & \textbf{0.748} & \textbf{0.822} & \textbf{0.769} & \textbf{0.845} & \textbf{0.817} & \textbf{0.836} & \textbf{0.769} & \textbf{0.832} & \textbf{0.327} & \textbf{0.176} & \textbf{0.358} & \textbf{0.507} & \textbf{0.457} & 0.562 & 0.634 & 0.322 & 0.617 & \textbf{0.598} & 0.324 & 0.395 & 0.456 \\
         & \methodpad{AE}      & 0.619 & 0.706 & 0.649 & 0.780 & 0.732 & 0.726 & 0.730 & 0.667 & 0.056 & 0.034 & 0.097 & 0.126 & 0.303 & 0.572 & 0.630 & 0.318 & 0.617 & 0.567 & 0.261 & 0.342 & 0.428 \\
         & \methodpad{\method}      & 0.706 & 0.794 & 0.738 & 0.822 & 0.797 & 0.806 & 0.735 & 0.803 & 0.199 & 0.094 & 0.266 & 0.299 & 0.435 & 0.589 & 0.649 & 0.329 & 0.616 & 0.592 & \textbf{0.328} & \textbf{0.441} & \textbf{0.529} \\
        \hline
        \noalign{\vskip 0.4ex}
        \dimblock{2} & \methodpad{PCA}     & 0.284 & 0.338 & 0.270 & 0.348 & 0.351 & 0.344 & 0.363 & \textbf{0.000} & \textbf{0.000} & \textbf{0.000} & \textbf{0.000} & \textbf{0.000} & \textbf{0.001} & \textbf{0.540} & 0.531 & 0.240 & 0.534 & 0.518 & \textbf{0.132} & 0.128 & 0.178 \\
         & \methodpad{RP}      & 0.359 & \textbf{0.419} & \textbf{0.337} & 0.384 & 0.362 & \textbf{0.411} & 0.373 & \textbf{0.000} & \textbf{0.000} & \textbf{0.000} & \textbf{0.000} & \textbf{0.000} & 0.000 & 0.523 & 0.529 & 0.230 & 0.536 & 0.466 & 0.081 & 0.031 & 0.046 \\
         & \methodpad{RS}      & 0.312 & 0.262 & 0.284 & \textbf{0.387} & 0.372 & 0.292 & \textbf{0.381} & \textbf{0.000} & \textbf{0.000} & \textbf{0.000} & \textbf{0.000} & \textbf{0.000} & \textbf{0.001} & 0.511 & \textbf{0.570} & 0.246 & 0.513 & 0.528 & 0.095 & 0.061 & 0.057 \\
         & \methodpad{Trunc}      & \textbf{0.452} & 0.322 & 0.290 & 0.381 & \textbf{0.381} & 0.379 & 0.368 & \textbf{0.000} & \textbf{0.000} & \textbf{0.000} & \textbf{0.000} & \textbf{0.000} & \textbf{0.001} & 0.505 & 0.523 & 0.242 & 0.531 & \textbf{0.547} & 0.130 & 0.069 & 0.073 \\
         & \methodpad{AE}      & -- & -- & -- & -- & -- & -- & -- & -- & -- & -- & -- & -- & -- & -- & -- & -- & -- & -- & -- & -- & -- \\
         & \methodpad{\method}      & 0.198 & 0.322 & 0.216 & 0.264 & 0.369 & 0.271 & 0.356 & \textbf{0.000} & \textbf{0.000} & \textbf{0.000} & \textbf{0.000} & \textbf{0.000} & \textbf{0.001} & 0.498 & 0.564 & \textbf{0.247} & \textbf{0.558} & 0.489 & 0.124 & \textbf{0.144} & \textbf{0.203} \\
        \end{tabular}%
        }
        \caption{Raw task scores for \texttt{Alibaba-NLP/gte-multilingual-base}.
          The autoencoder failed to converge at a target dimension of 2.}
        \label{tab:raw_mteb_scores_1}
        \end{table*}
        \vspace*{\fill}

        \begin{table*}[t]
        \centering
        \tiny
        \setlength{\tabcolsep}{2.0pt}
        \renewcommand{\arraystretch}{0.9}
        \resizebox{\textwidth}{!}{%
        \begin{tabular}{@{}c >{\fontsize{5}{5}\selectfont}l *{21}{>{\centering\arraybackslash}p{2.7em}}@{}}
        \textbf{Dim}\rule{0pt}{4.0em} & \textbf{Method}
          & \diaghead{STS12} & \diaghead{STS13} & \diaghead{STS14} & \diaghead{STS15}
          & \diaghead{STS16} & \diaghead{STSBenchmark} & \diaghead{SICK-R}
          & \diaghead{QuoraRetrieval} & \diaghead{HotpotQA} & \diaghead{DBPedia}
          & \diaghead{NQ} & \diaghead{MSMARCO} & \diaghead{ArguAna}
          & \diaghead{AmazonCounterfactualClassification}
          & \diaghead{AmazonPolarityClassification}
          & \diaghead{AmazonReviewsClassification} & \diaghead{ImdbClassification}
          & \diaghead{ToxicConversationsClassification}
          & \diaghead{ArxivClusteringS2S} & \diaghead{RedditClustering}
          & \diaghead{StackExchangeClustering} \\
        \hline\hline
        \noalign{\vskip 0.4ex}
        \textbf{512} & \methodpad{--} & 0.7366 & 0.8330 & 0.7917 & 0.8730 & 0.8360 & 0.8404 & 0.7672 & 0.8718 & 0.5648 & 0.3265 & 0.5156 & 0.6533 & 0.4674 & 0.6598 & 0.8242 & 0.2778 & 0.7087 & 0.6596 & 0.3456 & 0.4757 & 0.5399 \\
        \hline
        \noalign{\vskip 0.4ex}
        \dimblock{256} & \methodpad{PCA}     & 0.722 & 0.818 & 0.783 & 0.865 & 0.831 & 0.832 & \textbf{0.768} & 0.870 & 0.502 & 0.276 & 0.428 & 0.628 & 0.431 & \textbf{0.657} & \textbf{0.824} & 0.277 & 0.707 & \textbf{0.660} & 0.342 & \textbf{0.474} & 0.543 \\
         & \methodpad{RP}      & 0.733 & 0.826 & 0.787 & 0.864 & 0.827 & 0.831 & 0.766 & 0.864 & 0.477 & 0.274 & 0.455 & 0.622 & 0.441 & 0.625 & 0.795 & 0.269 & 0.676 & 0.617 & 0.303 & 0.409 & 0.469 \\
         & \methodpad{RS}      & 0.736 & 0.822 & 0.785 & 0.864 & 0.836 & 0.835 & 0.762 & 0.869 & 0.520 & 0.294 & 0.489 & 0.637 & 0.453 & 0.649 & 0.807 & 0.274 & 0.700 & 0.655 & 0.328 & 0.441 & 0.504 \\
         & \methodpad{Trunc}      & 0.739 & 0.829 & 0.786 & 0.869 & 0.833 & 0.837 & 0.764 & 0.867 & 0.522 & 0.296 & 0.493 & 0.635 & 0.447 & 0.655 & 0.811 & 0.276 & 0.694 & 0.643 & 0.325 & 0.446 & 0.507 \\
         & \methodpad{AE}      & \textbf{0.747} & 0.812 & 0.766 & 0.844 & 0.816 & 0.808 & 0.733 & 0.842 & 0.405 & 0.281 & 0.416 & 0.573 & 0.440 & 0.594 & 0.786 & 0.262 & 0.673 & 0.632 & 0.257 & 0.398 & 0.435 \\
         & \methodpad{\method}      & 0.738 & \textbf{0.834} & \textbf{0.793} & \textbf{0.873} & \textbf{0.837} & \textbf{0.841} & \textbf{0.768} & \textbf{0.871} & \textbf{0.563} & \textbf{0.321} & \textbf{0.515} & \textbf{0.649} & \textbf{0.468} & 0.656 & 0.823 & \textbf{0.278} & \textbf{0.709} & 0.658 & \textbf{0.345} & 0.470 & \textbf{0.544} \\
        \hline
        \noalign{\vskip 0.4ex}
        \dimblock{128} & \methodpad{PCA}     & 0.730 & 0.816 & 0.781 & 0.861 & 0.823 & 0.827 & 0.756 & 0.856 & 0.455 & 0.266 & 0.379 & 0.603 & 0.418 & 0.628 & \textbf{0.817} & 0.273 & 0.697 & 0.649 & 0.332 & 0.477 & \textbf{0.553} \\
         & \methodpad{RP}      & 0.733 & 0.816 & 0.781 & 0.851 & 0.813 & 0.826 & \textbf{0.763} & 0.855 & 0.388 & 0.214 & 0.396 & 0.598 & 0.414 & 0.608 & 0.774 & 0.262 & 0.661 & 0.599 & 0.259 & 0.342 & 0.380 \\
         & \methodpad{RS}      & 0.740 & 0.816 & 0.779 & 0.854 & 0.827 & 0.828 & 0.758 & 0.860 & 0.430 & 0.243 & 0.430 & 0.621 & 0.430 & 0.628 & 0.764 & 0.267 & 0.664 & 0.649 & 0.285 & 0.378 & 0.419 \\
         & \methodpad{Trunc}      & 0.730 & 0.809 & 0.778 & 0.860 & 0.827 & 0.830 & 0.760 & 0.858 & 0.427 & 0.250 & 0.442 & 0.606 & 0.408 & \textbf{0.633} & 0.797 & 0.270 & 0.682 & \textbf{0.655} & 0.277 & 0.377 & 0.431 \\
         & \methodpad{AE}      & 0.652 & 0.713 & 0.667 & 0.752 & 0.732 & 0.726 & 0.694 & 0.612 & 0.016 & 0.010 & 0.027 & 0.047 & 0.161 & 0.560 & 0.728 & 0.241 & 0.641 & 0.587 & 0.148 & 0.252 & 0.289 \\
         & \methodpad{\method}      & \textbf{0.743} & \textbf{0.838} & \textbf{0.793} & \textbf{0.867} & \textbf{0.835} & \textbf{0.837} & 0.762 & \textbf{0.861} & \textbf{0.528} & \textbf{0.325} & \textbf{0.490} & \textbf{0.653} & \textbf{0.465} & 0.631 & \textbf{0.817} & \textbf{0.274} & \textbf{0.701} & 0.641 & \textbf{0.335} & \textbf{0.480} & 0.547 \\
        \hline
        \noalign{\vskip 0.4ex}
        \dimblock{64} & \methodpad{PCA}     & 0.717 & 0.798 & 0.757 & 0.838 & 0.801 & 0.805 & 0.751 & 0.835 & 0.243 & 0.133 & 0.231 & 0.442 & 0.363 & 0.577 & \textbf{0.813} & \textbf{0.264} & \textbf{0.699} & 0.609 & 0.262 & \textbf{0.455} & \textbf{0.501} \\
         & \methodpad{RP}      & 0.715 & 0.789 & 0.763 & 0.835 & 0.798 & 0.807 & \textbf{0.756} & 0.831 & 0.244 & 0.130 & 0.288 & 0.475 & 0.341 & 0.588 & 0.759 & 0.255 & 0.636 & 0.562 & 0.205 & 0.244 & 0.274 \\
         & \methodpad{RS}      & 0.730 & 0.800 & 0.756 & 0.832 & 0.808 & 0.810 & 0.743 & 0.838 & 0.266 & 0.153 & 0.299 & 0.538 & 0.359 & \textbf{0.619} & 0.714 & 0.254 & 0.635 & 0.620 & 0.213 & 0.264 & 0.315 \\
         & \methodpad{Trunc}      & 0.725 & 0.791 & 0.764 & 0.835 & 0.804 & 0.809 & 0.746 & 0.838 & 0.251 & 0.165 & 0.317 & 0.547 & 0.342 & 0.618 & 0.752 & 0.260 & 0.668 & \textbf{0.656} & 0.220 & 0.277 & 0.317 \\
         & \methodpad{AE}      & 0.719 & 0.783 & 0.736 & 0.816 & 0.790 & 0.780 & 0.720 & 0.807 & 0.177 & 0.141 & 0.253 & 0.444 & 0.355 & 0.563 & 0.778 & 0.252 & 0.675 & 0.622 & 0.199 & 0.364 & 0.399 \\
         & \methodpad{\method}      & \textbf{0.734} & \textbf{0.822} & \textbf{0.777} & \textbf{0.850} & \textbf{0.821} & \textbf{0.820} & \textbf{0.756} & \textbf{0.843} & \textbf{0.340} & \textbf{0.230} & \textbf{0.384} & \textbf{0.569} & \textbf{0.421} & 0.576 & 0.791 & 0.262 & 0.679 & 0.595 & \textbf{0.275} & 0.448 & 0.500 \\
        \hline
        \noalign{\vskip 0.4ex}
        \dimblock{32} & \methodpad{PCA}     & 0.680 & 0.752 & 0.711 & 0.794 & 0.765 & 0.767 & \textbf{0.741} & 0.775 & 0.071 & 0.024 & 0.077 & 0.174 & 0.256 & 0.566 & \textbf{0.807} & \textbf{0.256} & \textbf{0.708} & 0.593 & 0.194 & 0.369 & 0.409 \\
         & \methodpad{RP}      & 0.688 & 0.764 & 0.724 & 0.800 & 0.762 & 0.764 & 0.734 & 0.757 & 0.082 & 0.038 & 0.123 & 0.274 & 0.240 & 0.552 & 0.702 & 0.237 & 0.622 & 0.551 & 0.162 & 0.159 & 0.190 \\
         & \methodpad{RS}      & \textbf{0.713} & 0.763 & 0.735 & 0.799 & 0.779 & 0.777 & 0.730 & 0.771 & 0.077 & 0.042 & 0.119 & 0.337 & 0.245 & 0.588 & 0.674 & 0.246 & 0.633 & 0.609 & 0.160 & 0.161 & 0.198 \\
         & \methodpad{Trunc}      & 0.699 & 0.749 & \textbf{0.736} & 0.796 & 0.773 & 0.766 & 0.727 & 0.764 & 0.078 & 0.052 & 0.124 & 0.298 & 0.235 & \textbf{0.593} & 0.705 & 0.244 & 0.656 & \textbf{0.641} & 0.157 & 0.176 & 0.209 \\
         & \methodpad{AE}      & 0.625 & 0.697 & 0.645 & 0.747 & 0.721 & 0.707 & 0.689 & 0.513 & 0.007 & 0.004 & 0.013 & 0.005 & 0.123 & 0.553 & 0.743 & 0.244 & 0.656 & 0.574 & 0.142 & 0.257 & 0.297 \\
         & \methodpad{\method}      & 0.711 & \textbf{0.778} & 0.731 & \textbf{0.820} & \textbf{0.785} & \textbf{0.783} & 0.722 & \textbf{0.796} & \textbf{0.114} & \textbf{0.081} & \textbf{0.182} & \textbf{0.338} & \textbf{0.350} & 0.566 & 0.751 & 0.246 & 0.659 & 0.585 & \textbf{0.226} & \textbf{0.398} & \textbf{0.453} \\
        \hline
        \noalign{\vskip 0.4ex}
        \dimblock{2} & \methodpad{PCA}     & \textbf{0.390} & 0.338 & 0.272 & 0.288 & 0.363 & \textbf{0.392} & 0.323 & \textbf{0.000} & \textbf{0.000} & 0.000 & \textbf{0.000} & \textbf{0.000} & 0.000 & 0.512 & 0.562 & \textbf{0.225} & 0.518 & 0.519 & 0.106 & 0.116 & 0.155 \\
         & \methodpad{RP}      & 0.267 & 0.295 & \textbf{0.279} & 0.339 & \textbf{0.385} & 0.337 & \textbf{0.346} & \textbf{0.000} & \textbf{0.000} & 0.000 & \textbf{0.000} & \textbf{0.000} & \textbf{0.003} & 0.506 & \textbf{0.620} & 0.217 & \textbf{0.600} & 0.540 & 0.084 & 0.038 & 0.061 \\
         & \methodpad{RS}      & 0.359 & 0.288 & 0.277 & 0.243 & 0.369 & 0.309 & 0.338 & \textbf{0.000} & \textbf{0.000} & 0.000 & \textbf{0.000} & \textbf{0.000} & 0.001 & 0.524 & 0.575 & 0.222 & 0.561 & 0.515 & 0.081 & 0.038 & 0.048 \\
         & \methodpad{Trunc}      & 0.357 & 0.275 & 0.234 & 0.317 & 0.324 & 0.257 & 0.285 & \textbf{0.000} & \textbf{0.000} & 0.000 & \textbf{0.000} & \textbf{0.000} & 0.001 & 0.505 & 0.537 & 0.210 & 0.511 & \textbf{0.567} & 0.087 & 0.046 & 0.051 \\
         & \methodpad{AE}      & -- & -- & -- & -- & -- & -- & -- & -- & -- & -- & -- & -- & -- & -- & -- & -- & -- & -- & -- & -- & -- \\
         & \methodpad{\method}      & 0.218 & \textbf{0.373} & 0.256 & \textbf{0.340} & 0.354 & 0.234 & 0.294 & \textbf{0.000} & \textbf{0.000} & \textbf{0.001} & \textbf{0.000} & \textbf{0.000} & 0.002 & \textbf{0.528} & 0.533 & 0.216 & 0.544 & 0.531 & \textbf{0.112} & \textbf{0.132} & \textbf{0.164} \\
        \end{tabular}%
        }
        \caption{Raw task scores for \texttt{jinaai/jina-embeddings-v2-small-en}.
          The autoencoder failed to converge at a target dimension of 2.}
        \label{tab:raw_mteb_scores_2}
        \end{table*}
        \vspace*{\fill}

        \begin{table*}[t]
        \centering
        \tiny
        \setlength{\tabcolsep}{2.0pt}
        \renewcommand{\arraystretch}{0.9}
        \resizebox{\textwidth}{!}{%
        \begin{tabular}{@{}c >{\fontsize{5}{5}\selectfont}l *{21}{>{\centering\arraybackslash}p{2.7em}}@{}}
        \textbf{Dim}\rule{0pt}{4.0em} & \textbf{Method}
          & \diaghead{STS12} & \diaghead{STS13} & \diaghead{STS14} & \diaghead{STS15}
          & \diaghead{STS16} & \diaghead{STSBenchmark} & \diaghead{SICK-R}
          & \diaghead{QuoraRetrieval} & \diaghead{HotpotQA} & \diaghead{DBPedia}
          & \diaghead{NQ} & \diaghead{MSMARCO} & \diaghead{ArguAna}
          & \diaghead{AmazonCounterfactualClassification}
          & \diaghead{AmazonPolarityClassification}
          & \diaghead{AmazonReviewsClassification} & \diaghead{ImdbClassification}
          & \diaghead{ToxicConversationsClassification}
          & \diaghead{ArxivClusteringS2S} & \diaghead{RedditClustering}
          & \diaghead{StackExchangeClustering} \\
        \hline\hline
        \noalign{\vskip 0.4ex}
        \textbf{1024} & \methodpad{--} & 0.7712 & 0.8006 & 0.7677 & 0.8607 & 0.8410 & 0.8460 & 0.8116 & 0.8718 & 0.6515 & 0.3925 & 0.5303 & 0.6699 & 0.6755 & 0.7481 & 0.8238 & 0.3863 & 0.7994 & 0.6436 & 0.4388 & 0.5123 & 0.6443 \\
        \hline
        \noalign{\vskip 0.4ex}
        \dimblock{256} & \methodpad{PCA}     & 0.767 & \textbf{0.821} & 0.768 & 0.860 & 0.844 & 0.847 & 0.809 & 0.873 & 0.547 & \textbf{0.225} & \textbf{0.399} & \textbf{0.538} & 0.671 & 0.703 & 0.810 & 0.379 & 0.785 & 0.632 & 0.429 & 0.509 & 0.631 \\
         & \methodpad{RP}      & 0.763 & 0.801 & 0.759 & 0.850 & 0.842 & 0.842 & 0.803 & 0.869 & 0.509 & 0.157 & 0.311 & 0.462 & 0.649 & 0.710 & 0.788 & 0.353 & 0.734 & 0.603 & 0.425 & 0.469 & 0.606 \\
         & \methodpad{RS}      & 0.759 & 0.797 & 0.760 & 0.851 & 0.834 & 0.836 & 0.807 & 0.872 & 0.512 & 0.142 & 0.311 & 0.476 & 0.655 & \textbf{0.713} & 0.768 & 0.365 & 0.752 & 0.632 & 0.427 & 0.468 & 0.597 \\
         & \methodpad{Trunc}      & 0.767 & 0.799 & 0.756 & 0.856 & 0.836 & 0.842 & \textbf{0.812} & 0.868 & 0.501 & 0.150 & 0.304 & 0.463 & 0.664 & 0.689 & \textbf{0.818} & \textbf{0.385} & 0.783 & 0.619 & 0.432 & 0.489 & 0.635 \\
         & \methodpad{AE}      & \textbf{0.793} & 0.811 & 0.764 & 0.831 & 0.837 & 0.826 & 0.796 & 0.866 & 0.492 & 0.109 & 0.286 & 0.407 & \textbf{0.672} & 0.709 & 0.781 & 0.369 & \textbf{0.789} & 0.621 & 0.419 & 0.450 & 0.583 \\
         & \methodpad{\method}      & 0.779 & 0.819 & \textbf{0.775} & \textbf{0.861} & \textbf{0.848} & \textbf{0.849} & 0.811 & \textbf{0.875} & \textbf{0.567} & 0.179 & 0.366 & 0.514 & \textbf{0.672} & \textbf{0.713} & 0.815 & 0.381 & 0.787 & \textbf{0.637} & \textbf{0.433} & \textbf{0.516} & \textbf{0.640} \\
        \hline
        \noalign{\vskip 0.4ex}
        \dimblock{128} & \methodpad{PCA}     & 0.760 & 0.824 & 0.758 & 0.851 & 0.833 & 0.838 & 0.800 & 0.864 & 0.456 & \textbf{0.227} & \textbf{0.376} & \textbf{0.537} & 0.655 & 0.670 & 0.787 & 0.368 & 0.757 & 0.621 & 0.414 & 0.503 & 0.618 \\
         & \methodpad{RP}      & 0.750 & 0.799 & 0.751 & 0.841 & 0.834 & 0.837 & 0.795 & 0.862 & 0.405 & 0.126 & 0.261 & 0.394 & 0.607 & 0.686 & 0.758 & 0.338 & 0.713 & 0.601 & 0.415 & 0.425 & 0.553 \\
         & \methodpad{RS}      & 0.754 & 0.788 & 0.746 & 0.839 & 0.828 & 0.827 & 0.797 & 0.863 & 0.397 & 0.100 & 0.244 & 0.431 & 0.616 & \textbf{0.699} & 0.740 & 0.351 & 0.720 & \textbf{0.628} & 0.411 & 0.413 & 0.523 \\
         & \methodpad{Trunc}      & 0.765 & 0.794 & 0.750 & 0.849 & 0.830 & 0.840 & \textbf{0.810} & 0.861 & 0.420 & 0.131 & 0.244 & 0.419 & 0.644 & 0.660 & \textbf{0.795} & \textbf{0.384} & \textbf{0.764} & 0.597 & \textbf{0.426} & 0.462 & 0.618 \\
         & \methodpad{AE}      & \textbf{0.798} & 0.824 & 0.757 & 0.834 & 0.832 & 0.824 & 0.794 & 0.860 & 0.421 & 0.138 & 0.302 & 0.457 & 0.646 & 0.660 & 0.763 & 0.360 & 0.742 & 0.599 & 0.400 & 0.466 & 0.582 \\
         & \methodpad{\method}      & 0.779 & \textbf{0.830} & \textbf{0.773} & \textbf{0.859} & \textbf{0.844} & \textbf{0.848} & 0.805 & \textbf{0.868} & \textbf{0.482} & 0.178 & 0.362 & 0.502 & \textbf{0.656} & 0.673 & 0.792 & 0.372 & 0.754 & 0.622 & 0.423 & \textbf{0.505} & \textbf{0.630} \\
        \hline
        \noalign{\vskip 0.4ex}
        \dimblock{64} & \methodpad{PCA}     & 0.746 & 0.807 & 0.738 & 0.832 & 0.817 & 0.823 & 0.792 & 0.846 & 0.295 & \textbf{0.168} & \textbf{0.288} & \textbf{0.463} & 0.605 & 0.625 & \textbf{0.771} & 0.359 & 0.722 & 0.586 & 0.378 & 0.472 & 0.576 \\
         & \methodpad{RP}      & 0.755 & 0.781 & 0.723 & 0.823 & 0.819 & 0.817 & 0.782 & 0.844 & 0.230 & 0.073 & 0.160 & 0.296 & 0.520 & 0.655 & 0.737 & 0.323 & 0.670 & 0.555 & 0.389 & 0.324 & 0.451 \\
         & \methodpad{RS}      & 0.742 & 0.766 & 0.726 & 0.815 & 0.811 & 0.811 & 0.777 & 0.841 & 0.205 & 0.050 & 0.127 & 0.311 & 0.532 & \textbf{0.660} & 0.705 & 0.318 & 0.688 & 0.554 & 0.378 & 0.319 & 0.397 \\
         & \methodpad{Trunc}      & 0.746 & 0.794 & 0.737 & 0.834 & 0.819 & 0.827 & \textbf{0.803} & 0.845 & 0.286 & 0.096 & 0.188 & 0.306 & 0.595 & 0.617 & 0.770 & \textbf{0.362} & \textbf{0.736} & 0.594 & \textbf{0.407} & 0.423 & 0.578 \\
         & \methodpad{AE}      & \textbf{0.773} & 0.806 & 0.738 & 0.827 & 0.815 & 0.827 & 0.787 & 0.842 & 0.242 & 0.124 & 0.230 & 0.426 & 0.599 & 0.618 & 0.756 & 0.356 & 0.714 & 0.589 & 0.373 & 0.465 & 0.567 \\
         & \methodpad{\method}      & 0.765 & \textbf{0.817} & \textbf{0.757} & \textbf{0.843} & \textbf{0.830} & \textbf{0.836} & 0.801 & \textbf{0.853} & \textbf{0.309} & 0.143 & 0.281 & 0.435 & \textbf{0.609} & 0.631 & 0.763 & 0.354 & 0.690 & \textbf{0.600} & 0.392 & \textbf{0.473} & \textbf{0.598} \\
        \hline
        \noalign{\vskip 0.4ex}
        \dimblock{32} & \methodpad{PCA}     & 0.704 & 0.783 & 0.703 & 0.805 & 0.793 & 0.791 & 0.780 & 0.802 & 0.117 & \textbf{0.063} & \textbf{0.152} & \textbf{0.247} & \textbf{0.520} & 0.603 & 0.754 & \textbf{0.352} & 0.682 & 0.581 & 0.339 & 0.424 & 0.537 \\
         & \methodpad{RP}      & 0.716 & 0.752 & 0.684 & 0.789 & 0.781 & 0.781 & 0.756 & 0.784 & 0.072 & 0.019 & 0.060 & 0.102 & 0.388 & 0.612 & 0.658 & 0.294 & 0.661 & 0.579 & 0.338 & 0.224 & 0.301 \\
         & \methodpad{RS}      & 0.711 & 0.743 & 0.694 & 0.778 & 0.786 & 0.779 & 0.745 & 0.763 & 0.056 & 0.013 & 0.031 & 0.115 & 0.350 & \textbf{0.646} & 0.709 & 0.294 & 0.673 & 0.558 & 0.307 & 0.208 & 0.269 \\
         & \methodpad{Trunc}      & \textbf{0.735} & 0.776 & 0.710 & \textbf{0.817} & 0.794 & 0.803 & \textbf{0.788} & \textbf{0.809} & \textbf{0.123} & 0.056 & 0.116 & 0.226 & 0.498 & 0.577 & 0.747 & 0.351 & \textbf{0.716} & 0.583 & \textbf{0.379} & 0.382 & 0.526 \\
         & \methodpad{AE}      & 0.732 & 0.761 & 0.689 & 0.799 & 0.787 & 0.790 & 0.776 & 0.781 & 0.068 & 0.036 & 0.082 & 0.126 & 0.478 & 0.593 & \textbf{0.758} & 0.346 & 0.691 & 0.565 & 0.300 & 0.411 & 0.500 \\
         & \methodpad{\method}      & 0.719 & \textbf{0.784} & \textbf{0.720} & 0.810 & \textbf{0.802} & \textbf{0.809} & 0.787 & 0.808 & 0.109 & 0.057 & 0.127 & 0.221 & 0.516 & 0.611 & 0.748 & 0.343 & 0.669 & \textbf{0.586} & 0.369 & \textbf{0.426} & \textbf{0.568} \\
        \hline
        \noalign{\vskip 0.4ex}
        \dimblock{2} & \methodpad{PCA}     & 0.305 & \textbf{0.356} & 0.269 & 0.331 & 0.361 & 0.329 & 0.367 & \textbf{0.000} & \textbf{0.000} & \textbf{0.000} & \textbf{0.000} & \textbf{0.000} & \textbf{0.003} & 0.535 & 0.568 & \textbf{0.253} & 0.606 & 0.523 & 0.148 & 0.150 & 0.199 \\
         & \methodpad{RP}      & 0.400 & 0.285 & \textbf{0.287} & 0.350 & 0.329 & 0.340 & 0.378 & \textbf{0.000} & \textbf{0.000} & \textbf{0.000} & \textbf{0.000} & \textbf{0.000} & 0.001 & 0.561 & 0.573 & 0.237 & 0.563 & \textbf{0.542} & 0.107 & 0.049 & 0.062 \\
         & \methodpad{RS}      & 0.386 & 0.271 & 0.267 & 0.330 & 0.326 & 0.352 & 0.378 & \textbf{0.000} & \textbf{0.000} & \textbf{0.000} & \textbf{0.000} & \textbf{0.000} & 0.001 & \textbf{0.613} & 0.567 & 0.236 & 0.543 & 0.479 & 0.114 & 0.045 & 0.065 \\
         & \methodpad{Trunc}      & \textbf{0.435} & 0.292 & 0.273 & 0.329 & 0.361 & 0.382 & \textbf{0.380} & \textbf{0.000} & \textbf{0.000} & \textbf{0.000} & \textbf{0.000} & \textbf{0.000} & 0.001 & 0.499 & 0.497 & 0.221 & 0.526 & 0.518 & 0.115 & 0.072 & 0.086 \\
         & \methodpad{AE}      & 0.366 & 0.291 & 0.285 & 0.331 & \textbf{0.385} & \textbf{0.387} & 0.374 & \textbf{0.000} & \textbf{0.000} & \textbf{0.000} & \textbf{0.000} & \textbf{0.000} & 0.000 & 0.511 & 0.507 & 0.203 & 0.514 & 0.489 & 0.116 & 0.068 & 0.072 \\
         & \methodpad{\method}      & 0.225 & 0.205 & 0.236 & \textbf{0.365} & 0.330 & 0.289 & 0.337 & \textbf{0.000} & \textbf{0.000} & \textbf{0.000} & \textbf{0.000} & \textbf{0.000} & 0.000 & 0.543 & \textbf{0.586} & 0.239 & \textbf{0.618} & 0.506 & \textbf{0.160} & \textbf{0.159} & \textbf{0.237} \\
        \end{tabular}%
        }
        \caption{Raw task scores for \texttt{Qwen/Qwen3-Embedding-0.6B}.}
        \label{tab:raw_mteb_scores_3}
        \end{table*}
        \vspace*{\fill}

        \begin{table*}[t]
        \centering
        \tiny
        \setlength{\tabcolsep}{2.0pt}
        \renewcommand{\arraystretch}{0.9}
        \resizebox{\textwidth}{!}{%
        \begin{tabular}{@{}c >{\fontsize{5}{5}\selectfont}l *{21}{>{\centering\arraybackslash}p{2.7em}}@{}}
        \textbf{Dim}\rule{0pt}{4.0em} & \textbf{Method}
          & \diaghead{STS12} & \diaghead{STS13} & \diaghead{STS14} & \diaghead{STS15}
          & \diaghead{STS16} & \diaghead{STSBenchmark} & \diaghead{SICK-R}
          & \diaghead{QuoraRetrieval} & \diaghead{HotpotQA} & \diaghead{DBPedia}
          & \diaghead{NQ} & \diaghead{MSMARCO} & \diaghead{ArguAna}
          & \diaghead{AmazonCounterfactualClassification}
          & \diaghead{AmazonPolarityClassification}
          & \diaghead{AmazonReviewsClassification} & \diaghead{ImdbClassification}
          & \diaghead{ToxicConversationsClassification}
          & \diaghead{ArxivClusteringS2S} & \diaghead{RedditClustering}
          & \diaghead{StackExchangeClustering} \\
        \hline\hline
        \noalign{\vskip 0.4ex}
        \textbf{768} & \methodpad{--} & 0.7263 & 0.8348 & 0.7800 & 0.8566 & 0.8003 & 0.8342 & 0.8059 & 0.8746 & 0.3929 & 0.3209 & 0.5045 & 0.6668 & 0.4654 & 0.6222 & 0.6714 & 0.2683 & 0.7117 & 0.6105 & 0.3935 & 0.5463 & 0.5365 \\
        \noalign{\vskip 0.4ex}
        \dimblock{512} & \methodpad{PCA}     & 0.763 & \textbf{0.811} & 0.766 & \textbf{0.862} & 0.843 & \textbf{0.848} & 0.811 & \textbf{0.878} & 0.585 & \textbf{0.213} & \textbf{0.396} & \textbf{0.558} & 0.672 & 0.737 & 0.820 & 0.385 & 0.795 & \textbf{0.644} & 0.436 & \textbf{0.517} & 0.647 \\
         & \methodpad{RP}      & 0.766 & 0.795 & 0.763 & 0.853 & 0.841 & 0.842 & 0.804 & 0.872 & 0.554 & 0.156 & 0.335 & 0.473 & 0.662 & 0.720 & 0.807 & 0.362 & 0.759 & 0.621 & 0.431 & 0.497 & 0.626 \\
         & \methodpad{RS}      & 0.763 & 0.796 & 0.765 & 0.856 & 0.837 & 0.840 & 0.810 & 0.875 & 0.576 & 0.162 & 0.341 & 0.504 & 0.667 & 0.737 & 0.801 & 0.380 & 0.781 & 0.639 & 0.436 & 0.503 & 0.632 \\
         & \methodpad{Trunc}      & 0.772 & 0.803 & 0.765 & 0.861 & 0.842 & \textbf{0.848} & \textbf{0.816} & 0.872 & 0.558 & 0.162 & 0.340 & 0.496 & 0.677 & 0.737 & \textbf{0.830} & \textbf{0.388} & \textbf{0.802} & \textbf{0.644} & \textbf{0.439} & 0.500 & 0.644 \\
         & \methodpad{AE}      & \textbf{0.788} & 0.794 & 0.760 & 0.824 & 0.837 & 0.821 & 0.800 & 0.870 & 0.537 & 0.099 & 0.266 & 0.419 & 0.677 & 0.737 & 0.776 & 0.372 & 0.793 & 0.630 & 0.430 & 0.452 & 0.595 \\
         & \methodpad{\method}      & 0.776 & 0.808 & \textbf{0.771} & 0.861 & \textbf{0.844} & \textbf{0.848} & 0.811 & \textbf{0.878} & \textbf{0.593} & 0.172 & 0.360 & 0.519 & \textbf{0.680} & \textbf{0.741} & 0.821 & 0.386 & 0.796 & 0.643 & 0.436 & 0.511 & \textbf{0.648} \\
        \hline
        \hline
        \noalign{\vskip 0.4ex}
        \dimblock{256} & \methodpad{PCA}     & 0.719 & 0.832 & 0.775 & 0.853 & 0.797 & 0.831 & \textbf{0.811} & \textbf{0.874} & \textbf{0.380} & \textbf{0.327} & \textbf{0.500} & 0.654 & 0.462 & 0.603 & 0.663 & 0.265 & 0.698 & 0.601 & 0.391 & 0.540 & 0.517 \\
         & \methodpad{RP}      & 0.717 & 0.829 & 0.774 & 0.848 & 0.796 & 0.828 & 0.797 & 0.870 & 0.328 & 0.289 & 0.477 & \textbf{0.675} & 0.444 & 0.600 & 0.661 & 0.257 & 0.677 & 0.575 & 0.380 & 0.489 & 0.448 \\
         & \methodpad{RS}      & 0.724 & 0.832 & 0.777 & 0.849 & 0.792 & 0.826 & 0.801 & 0.871 & 0.340 & 0.299 & 0.483 & 0.648 & 0.456 & \textbf{0.613} & 0.641 & 0.256 & 0.693 & 0.596 & 0.383 & 0.508 & 0.480 \\
         & \methodpad{Trunc}      & 0.720 & 0.827 & 0.771 & 0.848 & 0.795 & 0.827 & 0.800 & 0.870 & 0.343 & 0.286 & 0.480 & 0.651 & 0.447 & 0.610 & 0.644 & 0.261 & 0.682 & 0.589 & 0.384 & 0.500 & 0.467 \\
         & \methodpad{AE}      & 0.695 & 0.809 & 0.758 & 0.836 & 0.744 & 0.806 & 0.759 & 0.862 & 0.367 & 0.312 & 0.492 & 0.627 & 0.429 & 0.576 & 0.625 & 0.254 & 0.679 & 0.573 & 0.351 & 0.430 & 0.360 \\
         & \methodpad{\method}      & \textbf{0.731} & \textbf{0.838} & \textbf{0.783} & \textbf{0.856} & \textbf{0.803} & \textbf{0.839} & 0.808 & \textbf{0.874} & 0.375 & 0.313 & 0.497 & 0.652 & \textbf{0.463} & 0.610 & \textbf{0.669} & \textbf{0.266} & \textbf{0.704} & \textbf{0.611} & \textbf{0.395} & \textbf{0.544} & \textbf{0.518} \\
        \hline
        \noalign{\vskip 0.4ex}
        \dimblock{128} & \methodpad{PCA}     & 0.704 & 0.816 & 0.751 & 0.833 & 0.771 & 0.808 & 0.803 & 0.864 & 0.290 & \textbf{0.296} & 0.464 & 0.599 & 0.451 & 0.571 & 0.634 & 0.255 & 0.667 & 0.569 & 0.376 & 0.525 & \textbf{0.494} \\
         & \methodpad{RP}      & 0.710 & 0.826 & 0.769 & 0.840 & 0.791 & 0.823 & 0.789 & 0.864 & 0.275 & 0.253 & 0.445 & \textbf{0.658} & 0.420 & 0.588 & \textbf{0.645} & 0.254 & 0.648 & 0.559 & 0.360 & 0.424 & 0.376 \\
         & \methodpad{RS}      & 0.718 & 0.821 & 0.766 & 0.839 & 0.784 & 0.817 & 0.792 & 0.865 & 0.266 & 0.244 & 0.452 & 0.623 & 0.443 & 0.602 & 0.606 & 0.247 & 0.645 & 0.575 & 0.360 & 0.440 & 0.401 \\
         & \methodpad{Trunc}      & 0.712 & 0.819 & 0.758 & 0.836 & 0.783 & 0.817 & 0.794 & 0.865 & 0.265 & 0.249 & 0.449 & 0.619 & 0.435 & \textbf{0.604} & 0.621 & 0.254 & 0.651 & \textbf{0.586} & 0.361 & 0.438 & 0.396 \\
         & \methodpad{AE}      & 0.722 & 0.825 & 0.756 & 0.834 & 0.791 & 0.829 & 0.792 & 0.863 & 0.272 & 0.272 & 0.455 & 0.603 & 0.441 & 0.561 & 0.615 & 0.253 & 0.656 & 0.566 & 0.356 & 0.506 & 0.443 \\
         & \methodpad{\method}      & \textbf{0.730} & \textbf{0.833} & \textbf{0.776} & \textbf{0.846} & \textbf{0.796} & \textbf{0.834} & \textbf{0.806} & \textbf{0.868} & \textbf{0.307} & 0.292 & \textbf{0.475} & 0.632 & \textbf{0.456} & 0.581 & 0.641 & \textbf{0.261} & \textbf{0.682} & 0.585 & \textbf{0.385} & \textbf{0.527} & 0.480 \\
        \hline
        \noalign{\vskip 0.4ex}
        \dimblock{64} & \methodpad{PCA}     & 0.664 & 0.784 & 0.714 & 0.809 & 0.744 & 0.773 & 0.791 & 0.841 & 0.141 & 0.172 & 0.388 & 0.522 & 0.402 & 0.559 & 0.617 & 0.249 & 0.657 & 0.544 & 0.350 & 0.497 & \textbf{0.460} \\
         & \methodpad{RP}      & 0.698 & 0.801 & 0.748 & 0.817 & \textbf{0.790} & 0.804 & 0.777 & 0.850 & \textbf{0.177} & 0.179 & 0.383 & \textbf{0.615} & 0.375 & 0.555 & \textbf{0.645} & 0.246 & 0.638 & 0.529 & 0.319 & 0.340 & 0.289 \\
         & \methodpad{RS}      & 0.704 & 0.801 & 0.749 & \textbf{0.825} & 0.770 & 0.803 & 0.777 & 0.850 & 0.153 & 0.160 & 0.387 & 0.588 & 0.392 & 0.573 & 0.572 & 0.242 & 0.623 & 0.568 & 0.307 & 0.344 & 0.275 \\
         & \methodpad{Trunc}      & 0.689 & 0.794 & 0.738 & 0.818 & 0.770 & 0.801 & 0.779 & 0.850 & 0.150 & 0.143 & 0.365 & 0.593 & 0.381 & \textbf{0.575} & 0.591 & 0.241 & 0.594 & 0.561 & 0.306 & 0.329 & 0.282 \\
         & \methodpad{AE}      & 0.675 & 0.793 & 0.720 & 0.812 & 0.770 & 0.797 & 0.786 & 0.841 & 0.138 & 0.175 & 0.374 & 0.517 & 0.400 & 0.560 & 0.615 & 0.249 & \textbf{0.658} & 0.550 & 0.346 & \textbf{0.501} & 0.449 \\
         & \methodpad{\method}      & \textbf{0.716} & \textbf{0.816} & \textbf{0.757} & \textbf{0.825} & 0.781 & \textbf{0.818} & \textbf{0.801} & \textbf{0.854} & 0.172 & \textbf{0.197} & \textbf{0.407} & 0.569 & \textbf{0.425} & 0.571 & 0.606 & \textbf{0.251} & \textbf{0.658} & \textbf{0.576} & \textbf{0.355} & 0.490 & 0.415 \\
        \hline
        \noalign{\vskip 0.4ex}
        \dimblock{32} & \methodpad{PCA}     & 0.612 & 0.742 & 0.658 & 0.777 & 0.706 & 0.719 & 0.756 & 0.792 & 0.039 & 0.054 & 0.235 & 0.356 & 0.323 & 0.543 & 0.609 & 0.239 & \textbf{0.640} & 0.532 & 0.312 & \textbf{0.428} & \textbf{0.404} \\
         & \methodpad{RP}      & 0.674 & \textbf{0.773} & 0.715 & 0.780 & \textbf{0.776} & 0.781 & 0.749 & 0.806 & \textbf{0.059} & 0.069 & 0.246 & 0.424 & 0.310 & 0.556 & \textbf{0.614} & 0.233 & 0.630 & 0.531 & 0.255 & 0.227 & 0.183 \\
         & \methodpad{RS}      & 0.680 & 0.769 & \textbf{0.725} & \textbf{0.797} & 0.749 & 0.779 & 0.759 & 0.802 & 0.055 & 0.063 & 0.247 & 0.417 & 0.322 & 0.556 & 0.570 & 0.229 & 0.597 & 0.542 & 0.251 & 0.241 & 0.179 \\
         & \methodpad{Trunc}      & 0.663 & 0.743 & 0.703 & 0.794 & 0.747 & 0.777 & 0.753 & 0.801 & 0.052 & 0.043 & 0.226 & \textbf{0.435} & 0.309 & \textbf{0.557} & 0.574 & 0.233 & 0.571 & 0.551 & 0.231 & 0.208 & 0.177 \\
         & \methodpad{AE}      & 0.614 & 0.739 & 0.649 & 0.773 & 0.725 & 0.732 & 0.753 & 0.789 & 0.033 & 0.052 & 0.221 & 0.340 & 0.296 & 0.539 & 0.589 & 0.236 & 0.635 & 0.534 & 0.299 & 0.419 & 0.388 \\
         & \methodpad{\method}      & \textbf{0.690} & 0.770 & 0.712 & 0.787 & 0.751 & \textbf{0.783} & \textbf{0.770} & \textbf{0.809} & 0.046 & \textbf{0.073} & \textbf{0.256} & 0.371 & \textbf{0.358} & 0.543 & 0.590 & \textbf{0.245} & 0.637 & \textbf{0.560} & \textbf{0.315} & 0.407 & 0.350 \\
        \hline
        \noalign{\vskip 0.4ex}
        \dimblock{2} & \methodpad{PCA}     & 0.340 & 0.331 & 0.274 & 0.259 & 0.346 & 0.279 & 0.345 & \textbf{0.001} & \textbf{0.000} & \textbf{0.000} & \textbf{0.000} & \textbf{0.000} & 0.001 & 0.511 & \textbf{0.573} & \textbf{0.211} & 0.570 & 0.497 & 0.113 & 0.136 & \textbf{0.119} \\
         & \methodpad{RP}      & 0.370 & 0.314 & 0.312 & 0.334 & \textbf{0.382} & \textbf{0.408} & 0.374 & 0.000 & \textbf{0.000} & \textbf{0.000} & \textbf{0.000} & \textbf{0.000} & 0.002 & \textbf{0.527} & 0.515 & 0.206 & 0.515 & 0.507 & 0.100 & 0.039 & 0.036 \\
         & \methodpad{RS}      & 0.355 & \textbf{0.359} & \textbf{0.327} & \textbf{0.392} & \textbf{0.382} & 0.392 & \textbf{0.395} & 0.000 & \textbf{0.000} & \textbf{0.000} & \textbf{0.000} & \textbf{0.000} & \textbf{0.003} & 0.511 & 0.505 & 0.205 & 0.524 & 0.493 & 0.092 & 0.049 & 0.051 \\
         & \methodpad{Trunc}      & 0.326 & 0.286 & 0.266 & 0.365 & 0.315 & 0.329 & 0.367 & 0.000 & \textbf{0.000} & \textbf{0.000} & \textbf{0.000} & \textbf{0.000} & 0.001 & 0.511 & 0.530 & 0.207 & \textbf{0.582} & 0.505 & 0.110 & 0.066 & 0.052 \\
         & \methodpad{AE}      & 0.181 & 0.331 & 0.240 & 0.310 & 0.319 & 0.214 & 0.297 & 0.000 & \textbf{0.000} & \textbf{0.000} & \textbf{0.000} & \textbf{0.000} & 0.001 & 0.514 & 0.523 & 0.201 & 0.526 & 0.509 & 0.093 & 0.103 & 0.101 \\
         & \methodpad{\method}      & \textbf{0.445} & 0.270 & 0.263 & 0.227 & 0.351 & 0.344 & 0.318 & \textbf{0.001} & \textbf{0.000} & \textbf{0.000} & \textbf{0.000} & \textbf{0.000} & 0.002 & 0.507 & 0.568 & 0.209 & 0.528 & \textbf{0.527} & \textbf{0.134} & \textbf{0.140} & 0.114 \\
        \end{tabular}%
        }
        \caption{Raw task scores for \texttt{sentence-transformers/all-mpnet-base-v2}.}
        \label{tab:raw_mteb_scores_4}
        \end{table*}
        \vspace*{\fill}

\end{document}